\documentclass[letterpaper]{article} 
\usepackage{aaai2027}  
\usepackage[hyphens]{url}  
\usepackage{graphicx} 
\usepackage{natbib}  
\usepackage{caption} 
\usepackage{algorithm}
\usepackage{algorithmic}

\usepackage{newfloat}
\usepackage{listings}
\usepackage{graphicx} 
\usepackage{xcolor}
\usepackage{tcolorbox}
\newtcolorbox{promptbox}{
    colback=gray!5,
    colframe=black!50,
    boxrule=0.5pt,
    arc=2pt,
    left=6pt, right=6pt, top=4pt, bottom=4pt,
    fontupper=\ttfamily\small
}

\usepackage{amsmath}
\usepackage{amssymb}
\DeclareCaptionStyle{ruled}{labelfont=normalfont,labelsep=colon,strut=off} 
\floatstyle{ruled}
\newfloat{listing}{tb}{lst}{}
\floatname{listing}{Listing}

\usepackage{booktabs}

\newcommand{\method}{\textbf{TesTAR} }

\title{Steer, Don't Retrain: Test-Time Aesthetic Refinement of Frozen Vision-Language Layout Generators}
\author{
    Chirag Sehgal\textsuperscript{1}\equalcontrib, 
    Nikitha SR\textsuperscript{2}\equalcontrib, 
    Aradhya N. Mathur\textsuperscript{2},
    Mayur Hemani\textsuperscript{2}, 
    Mausoom Sarkar\textsuperscript{2}
}
\affiliations{
    \textsuperscript{\rm 1}Indraprastha Institute of Information Technology, Delhi and Adobe Systems\\

    \textsuperscript{\rm 2}Adobe Systems\\
}

\begin{document}

\maketitle


\begin{abstract}
Large vision-language models (VLMs) have emerged as powerful graphic layout generators, yet they frequently produce unpresentable designs with failures including misalignment, content overlap, and disproportionate aspect ratios. We introduce \method (\textbf{Tes}t-\textbf{T}ime \textbf{A}esthetic \textbf{R}efinement), a lightweight optimisation framework that steers a frozen pretrained layout generator toward higher-quality outputs purely by modifying its input representation. At the core of \method is JADE (Judge for Aesthetic Design Evaluation), a specialized aesthetic scoring model that provides guidance during inference. Specifically, \method injects directional noise into a targeted set of visual canvas patches and optimizes this perturbation via policy gradients derived from JADE's evaluation of intermediate visual renders. This optimization loop refines the generated layouts without updating a single parameter of the underlying generator. Across Crello, CGL, and WebUI benchmarks, \method consistently outperforms state-of-the-art layout generation baselines in win-rate across multiple backbone models as judged by frontier VLMs along with JADE. Furthermore, controlled human evaluations demonstrate that JADE possesses a nuanced understanding of design aesthetics, outperforming proprietary multimodal models and serving as an effective reward signal for steering diverse VLMs. 
\end{abstract}
\section{Introduction}
\label{sec:intro}

Graphic layout generation, defined as the automated spatial arrangement of visual elements such as text, logos, hero images, and embellishments on a visual canvas, is a foundational component of modern digital design. In industries ranging from digital marketing and e-commerce to automated brand publishing, high-volume visual content creation demands rapid visually engaging design compositions. Traditional manual workflows are time-consuming and labor-intensive, requiring professional graphic designers to iteratively align bounding boxes, balance typographic hierarchies, and maintain spatial harmony. Consequently, automated layout generation models ~\cite{li2019layoutgangeneratinggraphiclayouts, jyothi2021layoutvaestochasticscenelayout} have emerged as a scalable solution to democratize design and streamline creative pipelines.

Recent advances in vision-language models (VLMs) have significantly improved layout generation by enabling models to parse multi-modal inputs (like category constraints, textual descriptions etc.) to predict structured bounding boxes~\cite{gupta2021layouttransformerlayoutgenerationcompletion, yang2024posterllavaconstructingunifiedmultimodal, patnaik2025aesthetiqenhancinggraphiclayout}. However, standard autoregressive VLMs operate over discretized coordinate tokens using a categorical cross-entropy objective. This setup suffers from two fundamental limitations for layout synthesis: \textit{(a)} cross-entropy treats spatial coordinates as independent categorical bins, failing to penalize errors proportionally to their continuous spatial distance~\cite{Kikuchi_2021, Yang_Huang_Lin_He_2023}, and \textit{(b)} token-level generation lacks a global feedback mechanism to evaluate the rendered composition holistically, which results in ignoring minor coordinate shifts in the pixel-space that drastically alter visual balance ~\cite{li2019layoutgangeneratinggraphiclayouts}. 

To mitigate these limitations, recent methods propose post-hoc refinement strategies, such as multi-agent critic frameworks \citep{wang2025segastepwiseevolutionparadigm, yu2024posteragent} and retrieval-augmented exemplars \citep{horita2024retrievalaugmentedlayouttransformercontentaware}. However, discrete text-based edits or multi-turn re-prompting are inherently coarse-grained, as text prompts cannot easily express continuous spatial shifts or produce reliable continuous rewards.
Furthermore, real-world graphic design is inherently subjective, characterized by unconstrained layout preferences and variable aspect ratios, while still exhibiting shared preference regularities at the aggregate level \cite{iigaya2021aesthetic}. This makes modeling comprehensive layout aesthetic rules and preferences highly non-trivial for the generative models. While standard architectures successfully process simple layouts, they often struggle with complex, highly nuanced designs. Consequently, we view an aesthetically suboptimal generation not merely as a local failure, but as an out-of-distribution sample relative to aggregate human design preferences and seek to steer it toward the human preference distribution of designs. This strongly motivates a per-sample test-time paradigm for layout optimization.

We introduce \textbf{TesTAR} (\textbf{Tes}t-\textbf{T}ime \textbf{A}esthetic \textbf{R}efinement), a model-agnostic framework that achieves fine-grained aesthetic refinement of layouts produced by a VLM-based layout generator, without altering its parameters or relying on text-editing loops. TesTAR steers the frozen generator’s output through continuous input-space noise injection guided by a specialized aesthetic reward model. The model is trained to evaluate fine-grained spatial alignment and graphic composition on rendered layouts and produce scalar rewards. Because the updates are to the input canvas (or background element) itself, no model parameters need to be updated. The inference-time application of the proposed method helps to overcome the specific departures from the distribution. 

Based on these insights, we present the following contributions: \textit{(a)} We propose \textbf{TesTAR}, a novel test-time optimization framework that achieves fine-grained layout refinement through continuous input-space steering, eliminating the need to retrain or modify frozen base VLMs. Through systematic analysis across internal VLM components, we identify the most effective noising medium for test-time optimization. \textit{(b)} We propose a layout judge model, \textbf{JADE}, to provide precise scalar rewards for spatial alignment, visual balance, and graphic composition. We demonstrate its superior alignment with human preference compared to existing visual metrics across extensive agreement studies. \textit{(c)} We demonstrate that TesTAR significantly improves layout quality across diverse benchmarks (Crello, CGL, WebUI), generalizing effectively to out-of-distribution design contexts where single-pass generation fails.
\section{Related Work}
\label{sec:related}

\subsection{Layout Generation with MLLMs}

 Content-aware layout generation methods condition the layout on both the semantic content of the design elements and the underlying background image. Earlier methods use generative adversarial networks~\cite{hsu2023posterlayoutnewbenchmarkapproach}, masked transformers~\cite{inoue2023flexiblemultimodaldocumentmodels} or diffusion~\cite{li2024layoutditexploringcontentgraphicbalance, chen2024alignedlayoutgenerationdiffusion}. More recent approaches fine-tune multimodal LLMs to output element bounding boxes as text, such as PosterLLaVA~\cite{yang2024posterllavaconstructingunifiedmultimodal} and PosterLLaMA~\cite{seol2024posterllamabridgingdesignability}, or as special layout tokens, as in AesthetiQ~\cite{patnaik2025aesthetiqenhancinggraphiclayout} and i-Design~\cite{patnaik2026idesign}. 
 

Despite these advances, even state-of-the-art MLLM-based generators frequently produce layouts that violate subtle design principles such as alignment, balance, spacing, and visual hierarchy, motivating a growing body of work on layout refinement. Existing approaches typically augment generation with additional reasoning (LayoutCoT~\cite{shi2026layoutcotunleashingdeepreasoning}), in-context learning (LayoutPrompter~\cite{lin2023layoutprompterawakendesignability},  PosterO~\cite{hsu2025posterostructuringlayouttrees}), retrieval based methods (RALF~\cite{horita2024retrievalaugmentedlayouttransformercontentaware}, CAL-RAG~\cite{forouzandehmehr2025calragretrievalaugmentedmultiagent})  or learned refinement modules SEGA~\cite{wang2025segastepwiseevolutionparadigm}. In contrast, we treat layout generation and refinement as separate problems. Assuming a frozen pretrained MLLM layout generator, we formulate refinement as a test-time optimization problem that iteratively improves the generated layout using aesthetic feedback, enabling our method to enhance the outputs of existing generators without requiring retraining or architectural modifications.


\subsection{Input based Model Steering}

Optimizing inputs rather than model weights is an established way to steer frozen models. Adversarial reprogramming~\cite{elsayed2018adversarialreprogrammingneuralnetworks} and visual prompting~\cite{bahng2022exploringvisualpromptsadapting} learn input perturbations or pixel-space prompts that adapt a frozen model to a new task. Test-time prompt tuning~\cite{shu2022testtimeprompttuningzeroshot} instead optimizes a prompt for each test sample by minimizing prediction entropy, and
RLPrompt~\cite{deng2022rlpromptoptimizingdiscretetext} trains a separate policy network with reinforcement learning to produce discrete text prompts. Reward-based noise optimization steers frozen diffusion models per sample~\cite{wallace2023endtoenddiffusionlatentoptimization, tang2024inferencetimealignmentdiffusionmodels,
eyring2024renoenhancingonesteptexttoimage}, typically by backpropagating the reward through the sampler. In contrast, adversarial attacks use input optimization to mislead a model~\cite{goodfellow2014explaining}. Although recent work such as VMA~\cite{wang2025attentionvisionlanguagemodel} applies image-space perturbations to adversarially steer vision-language model outputs, we repurpose input steering to improve generation quality and layout aesthetics on the target task.

\subsection{MLLM-as-Graphic-Design-Judge}

Recent MLLM-as-a-Judge approaches have demonstrated strong performance across a wide range of multimodal evaluation tasks~\cite{chen2024mllmasajudgeassessingmultimodalllmasajudge}. However, recent studies on graphic design and user interface evaluation~\cite{gopal2026designsensehumanpreferencedataset,luera2025mllmuijudgebenchmarking} show that existing MLLM judges struggle to reliably assess visual designs, exhibiting limitations in fine-grained perception of design principles and susceptibility to positional bias during comparative evaluation. Learned reward models such as ImageReward~\cite{xu2023imagerewardlearningevaluatinghuman} and HPSv3~\cite{ma2025hpsv3widespectrumhumanpreference} are trained on large-scale text-to-image preference datasets for evaluating image generation, rather than graphic design quality. As a result, they are not well suited for assessing the aesthetic quality of graphic layouts, where the objective is to reason about spatial organization and design principles instead of image realism or prompt fidelity. To address this gap, we introduce JADE, a dedicated reward model trained specifically for aesthetic evaluation of graphic design layouts, providing reliable scalar reward signals for test-time layout refinement.

\section{Methodology}
\label{sec:method}

\begin{figure*}[t]
    \centering
    \includegraphics[width=0.8\textwidth]{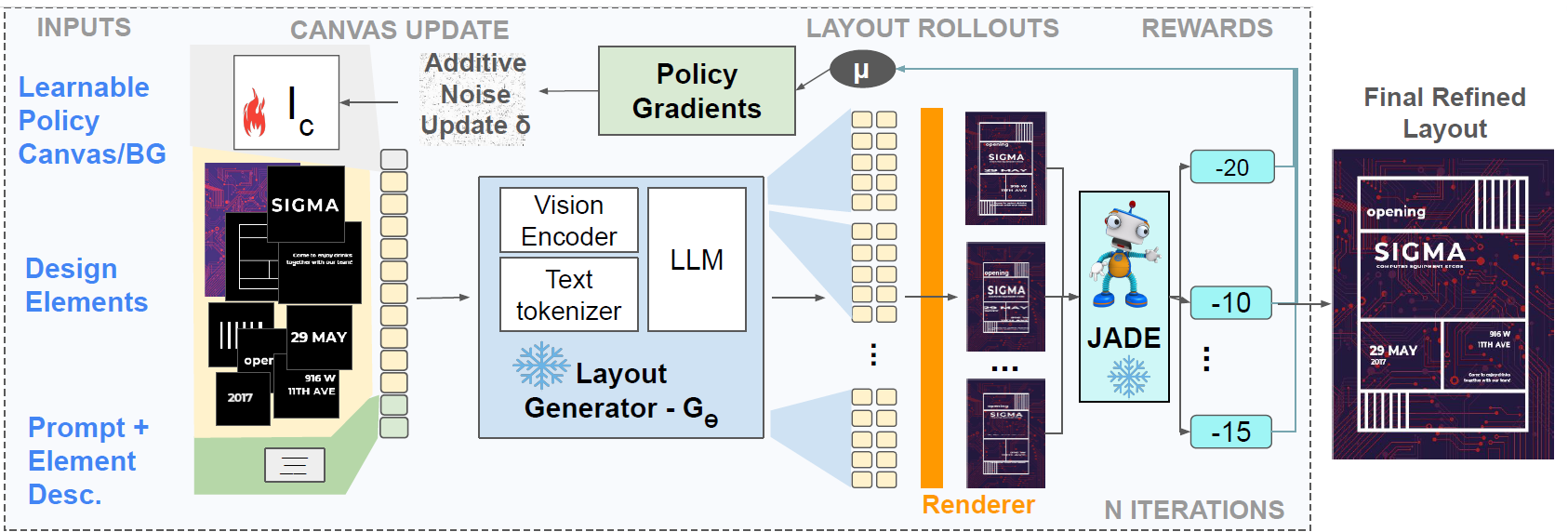}
    \caption{The perturbed canvas (perturbation $\delta$), design elements and textual descriptions, are provided as inputs to the pretrained layout generator $G_\theta$ (frozen), which produces multiple candidate layout rollouts. These are rendered into graphic designs and evaluated by our design-specific reward model, $\mathcal{J}$ (JADE). The resultant policy gradient updates the canvas perturbation, steering the frozen generator toward aesthetically superior layouts without modifying its parameters.}
    \label{fig:framework}
\end{figure*}

We formulate TesTAR as a model-agnostic test-time optimization paradigm that steers pre-trained layout generators toward higher aesthetic quality. Given a pre-trained generator $G_{\theta}$ with frozen parameters $\theta$ and an aesthetic evaluation model ($\mathcal{J}: \mathbb{R}^{H \times W \times C}\rightarrow\mathbb{R}$), our goal is to enhance the aesthetic quality of the generated layout without modifying the underlying generator weights. To this end, we optimize a learnable noise tensor $\xi_\phi$ taking inspiration from pixel space adversarial attacks \cite{wang2025attentionvisionlanguagemodel}. Unlike adversarial methods designed to impair output performance, we steer candidate generations toward higher-quality distributions using policy guidance from our human-aligned aesthetic reward model.

\paragraph{Guided generation by canvas perturbation.}
The generator $G_{\theta}$ typically requires that design elements (including a background and foreground elements such as text, logos, or embellishments) be provided as input. Most generators also accept a textual prompt $T$ describing the design context. For our formulation, we consider the first element (typically the background or an empty canvas) as a base canvas image $I_c \in \mathbb{R}^{H \times W \times C}$, and the remaining elements as a sequence $E = \{e_1, \ldots, e_n\}$.
To guide generation, we perturb the input canvas to form $o= I_c + \xi_\phi$. The generator $G_{\theta}$ autoregressively predicts layout tokens $[t_1, \ldots, t_k]$ encoding bounding boxes for positioning and sizing each design element. This prediction is conditioned on $o$, $E$, and $T$. A non-differentiable renderer $\mathcal{R}$ then maps these predicted tokens onto the original canvas $I_c$ to render the design as an image:
\begin{equation}
    I_\text{rendered} = \mathcal{R}\Big(G_\theta\big(I_c + \xi_\phi, E, T\big), I_c, E\Big)
\end{equation}

The rendered layout is evaluated by a judge model to compute a scalar aesthetic reward $r := \mathcal{J}(I_\text{rendered})$. We keep $\theta$ fixed and formulate test-time refinement as optimizing the noise parameters $\phi$ to maximize the aesthetic reward:
\begin{equation}
    \max_{\phi} \; \mathbb{E}_{a\sim\pi_{\epsilon}(.|s)}[\mathcal{J}\Big(\mathcal{R}\big(G_\theta(I_c + \xi_\phi, E, T), I_c, E\big)\Big)]
    \label{eq:objective}
\end{equation}

Because the rendering process $\mathcal{R}$ is non-differentiable, gradient-based backpropagation from $\mathcal{J}$ to $\phi$ is intractable. In Section~\ref{sec:rl}, we present a reinforcement learning framework to optimize Equation~\ref{eq:objective}. Detailed descriptions of $G_\theta$ and $\mathcal{J}$ are provided in Sections~\ref{sec:generator} and~\ref{sec:judge}, respectively.
\subsection{RL-Based Test-Time Optimization}
\label{sec:rl}

\paragraph{Overview.}


\label{sec:noise_inject}
We model the generation process as a stochastic policy $\pi_\phi(\cdot \mid s)$ parameterized by a pixelwise learnable noise tensor $\xi_\phi \in \mathbb{R}^{H \times W \times C}$, keeping the generator parameters $\theta$ entirely frozen, thus the policy can be defined as $\pi \triangleq f(.;G_{\theta}, \xi_{\phi})$. While the visual encoder of $G_\theta$ processes inputs into sequences of patch tokens, we restrict noise injection exclusively to the target canvas image or the state $s \triangleq I_c$ in pixel space, and the policy yields $o = I_c + \xi_\phi$ as the intermediate input to the function $G_\theta(.)$. Element image tokens and textual prompt tokens remain unperturbed, confining the optimization signal strictly to the visual canvas that governs layout composition. Taking $o$, $G_\theta$ predicts discrete layout token sequences. Following the REINFORCE algorithm~\cite{REINFORCE}, we update $\phi$ via policy gradients computed from scalar rewards $r = \mathcal{J}(I_\text{rendered})$ on rendered layouts $I_\text{rendered}$, steering $G_\theta$'s output distribution toward higher aesthetic quality without modifying its underlying weights. Since $\xi_\phi$ is simply a grid of learnable pixel noise, we refer to it hereafter simply as $\xi$ for notational convenience. We impose no norm bound on $\xi$ ($\epsilon=1$); only $I_c+\xi$ is clipped to $[0,1]$.

\paragraph{Rollout-Based Reward Estimation.}
For each input $(I_c, E, T)$, we sample $N$ independent layout rollouts
$\{a^{(i)}\}_{i=1}^N \sim \pi_\xi(\cdot \mid s)$. Each rollout yields a rendered design
$I^{(i)}_\text{rendered}$ and reward $r^{(i)} = \mathcal{J}(I^{(i)}_\text{rendered})$ scored by JADE.
We form a leave-one-out advantage estimate to reduce variance:
\begin{equation}
    \hat{A}^{(i)} = r^{(i)} - \frac{1}{N-1}\sum_{j \neq i} r^{(j)}.
\end{equation}

\paragraph{Policy Gradient Derivation.}
Let $o = I_c + \xi$ denote the perturbed canvas. The policy is the generator's
autoregressive distribution over layout token sequences $a = (y_1, \ldots, y_K)$:
\begin{equation}
    \pi_\xi(a \mid s) = p_\theta(a \mid o, E, T)
    = \prod_{t=1}^{K} p_\theta\big(y_t \mid y_{<t}, o, E, T\big).
\end{equation}
We minimize the policy loss averaged over $N$ rollouts,
\begin{equation}
    \mathcal{L}_\xi = -\frac{1}{N}\sum_{i=1}^N \hat{A}^{(i)} \log \pi_\xi\big(a^{(i)} \mid s\big),
\end{equation}
whose gradient is an unbiased estimate of the negative policy gradient
(the leave-one-out baseline is independent of $a^{(i)}$):
\begin{align*}
    \nabla_\xi \mathcal{L}_\xi
    = -\frac{1}{N}\sum_{i=1}^N \hat{A}^{(i)}\, \nabla_\xi \log \pi_\xi\big(a^{(i)} \mid s\big)
    \;
\\
    \approx\; -\,\mathbb{E}_{a \sim \pi_\xi}\big[A\, \nabla_\xi \log \pi_\xi(a \mid s)\big].
\end{align*}
Since $\partial o / \partial \xi = \mathbf{I}$, the score function reduces to the gradient of the
log-likelihood with respect to the canvas pixels,
\begin{equation}
    \nabla_\xi \log \pi_\xi(a \mid s)
    = \frac{\partial \log p_\theta(a \mid o, E, T)}{\partial o}\bigg|_{o = I_c + \xi},
    \label{eq:grad}
\end{equation}
computed by backpropagating through the LLM, projector, and ViT with $\theta$ frozen.
The non-differentiable renderer $\mathcal{R}$ enters only through the scalar rewards $r^{(i)}$.

Since $\xi$ is only a grid of noise, TesTAR adds no parameters to the generator, making it lightweight and modular. The same pre-trained $G_\theta$ can be steered toward different aesthetic targets by optimizing a separate $\xi$ per design, requiring no re-training. At test time the final layout is a single greedy decode from the optimised $\xi^*$; the rollouts only estimate the gradient and are never reranked.

\subsection{JADE: Judge for Aesthetic Design Evaluation}
\label{sec:judge}
Central to our framework is JADE, a design-specific reward model that provides dense and reliable reward signals for test-time layout refinement. To effectively guide policy optimization, the reward must align with human aesthetic preferences while remaining sensitive to incremental improvements in layout quality. Reward functions that saturate or produce inconsistent scores can destabilize policy optimization, making smooth and discriminative aesthetic assessment essential.

JADE maps a rendered layout $I_{\mathrm{rendered}}$ to a scalar aesthetic score $\mathcal{J}(I_{\mathrm{rendered}})$ which serves directly as the reward signal in our reinforcement learning framework. The following sections describe the perturbation generation process and the reward model training procedure.

\subsubsection{Dataset Preparation}
We build a synthetic paired preference dataset using the Crello training set~\cite{yamaguchi2021canvasvaelearninggeneratevector}, which contains $\sim\!19\text{k}$ diverse poster, document, and advertisement layouts. Specifically, we design a perturbation engine $\psi$ that introduces spatial noise into layout elements via dimension scaling, positional shifts, and element removal (Suppl.~\ref{sec:perturbation})\footnote{(Suppl. ) followed by a section, indicates that further details are provided in that section of Supplementary Material.}. This engine yields degraded layouts that are paired with the original ground-truth designs. By exhaustively sampling corruption types and perturbation degrees, we construct a large-scale synthetic dataset consisting of $\sim\!350\text{k}$ layout pairs.

\subsubsection{Model Training}
\label{sec:jade_training}

Following HPSv3~\cite{ma2025hpsv3widespectrumhumanpreference}, we formulate JADE as a pairwise preference model trained via a Bradley-Terry ranking objective over $\psi$ constructed pairs. 
JADE employs a pre-trained multimodal Large Language Model (MLLM) as its structural backbone, initialized from Qwen2-VL~\cite{yang2024qwen2technicalreport}. 
Specifically, the model processes a layout image alongside a corresponding judge prompt (Figure~\ref{fig:judge_prompt}).
We append a special \texttt{[REWARD]} token to the input text sequence; the backbone's pre-final layer representation of this token is subsequently extracted and routed through a Multi-Layer Perceptron (MLP) projection head to map it to a scalar reward score $\mathcal{J}(I) \in \mathbb{R}$. 
The entire network is optimized end-to-end using the following objective:
\begin{equation}
    \mathcal{L}_\text{BT} = -\mathbb{E}_{(I^+,\, I^-_\delta)}
    \left[\log \sigma\!\left(\mathcal{J}(I^+) - \mathcal{J}(I^-_\delta)\right)\right]
    \label{eq:bt_loss}
\end{equation}

where $\sigma$ is the sigmoid function. By training on this structured spectrum of degradations rather than isolated failure cases, the judge learns to recognize layout quality as a continuous property rather than a binary distinction, enabling fine-grained assessment of previously unseen layouts. We evaluate the effectiveness of this training scheme and the resulting judge's discriminative capability in Section~\ref{sec:experiments}.

\subsection{Pretrained Layout Generator}
\label{sec:generator}

The layout generator $G_\theta$ builds on standard vision-language models (VLMs) such as InternVL~\cite{zhu2025internvl3exploringadvancedtraining} and LLaVA~\cite{liu2023visualinstructiontuning}, comprising a vision transformer (ViT) encoder, an MLP projector, and a large language model (LLM) backbone. Given a blank canvas $I_c$ and a set of design elements $E=\{e_1,\ldots,e_n\}$, the ViT encodes the canvas and all visual elements, whose representations are projected into the LLM embedding space. These visual embeddings are concatenated with a task prompt $P$ and the textual descriptions of elements $D(e_i)$ to form the multimodal input sequence
\begin{equation}
X =
\left[
P,\,
\varphi(I_c),\,
x_1,\,
\ldots,\,
x_n
\right],
\end{equation}
where $\varphi(\cdot)$ denotes the visual embedding produced by the ViT followed by the MLP projector, and
\begin{equation}
x_i=
\begin{cases}
[D(e_i),\,\varphi(e_i)], & \text{if } e_i \text{ has a visual asset},\\
[D(e_i)], & \text{otherwise}.
\end{cases}
\end{equation}
The LLM autoregressively predicts a sequence of layout tokens $Y=G_\theta(X)$, which is subsequently decoded into the final layout $\mathcal{L}=\{b_i\}_{i=1}^{n}$.
Throughout our framework, all parameters of $G_\theta$ remain frozen, while optimization is performed solely over the injected perturbation in $I_c$ as described in Section~\ref{sec:rl}.
\section{Experiments}
In this section, we evaluate TesTAR's refinement performance across multiple datasets and independently pretrained layout generators (Section~\ref{sec:refinement}). We then ablate two core design choices, reward-model selection for the RL refinement loop (Section~\ref{sec:judge_refinement}) and the noise-injection strategy itself (Section~\ref{sec:noising}). Throughout, we report results primarily under JADE and GPT-5.4. To understand how well GPT-5.4 and JADE model human preferences before relying on them, we ground both against human aesthetic preference in a dedicated human study (Section~\ref{sec:human_agreement}), where JADE consistently attains the \textbf{highest} human-alignment scores among all the judges evaluated for design layout preference.

\label{sec:experiments}

\begin{figure*}[t]
    \centering
    \includegraphics[width=0.69\textwidth]{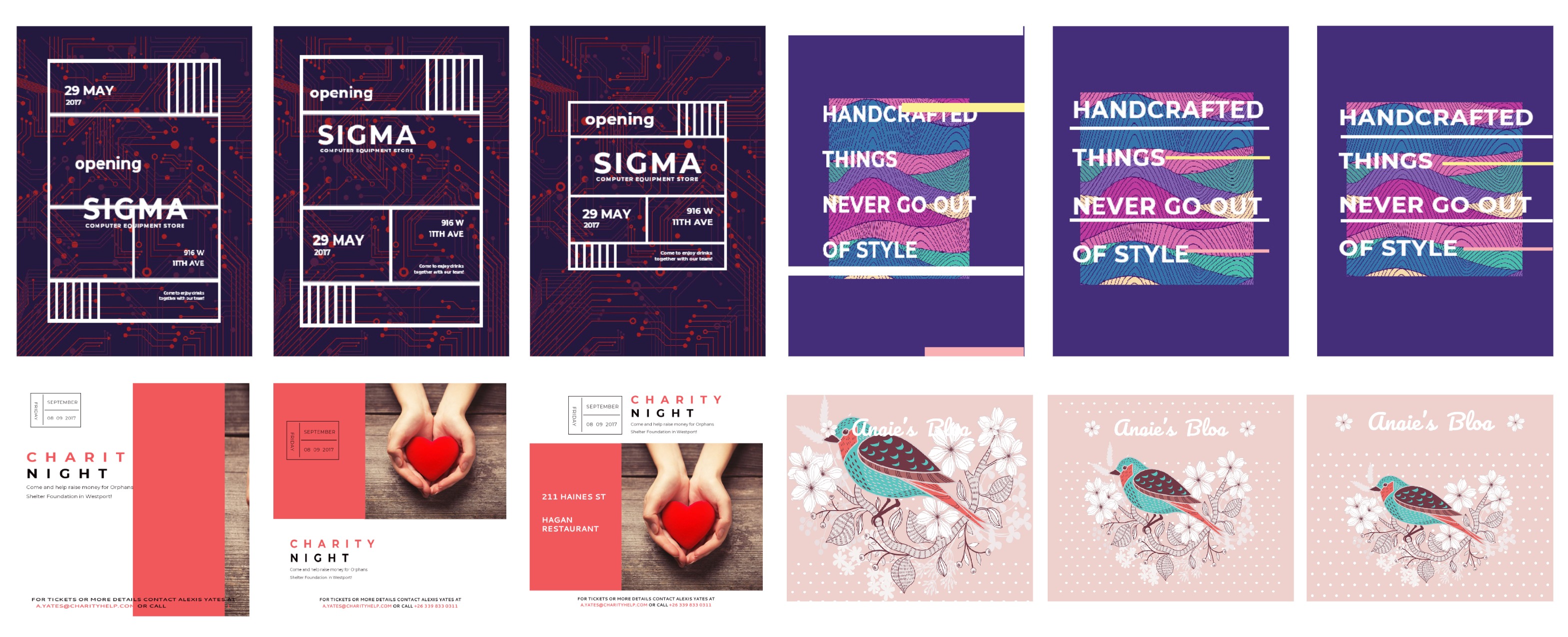}
    \caption{Qualitative result from Crello test set. From left to right for each sample: initial single-pass layout from i-Design, refined layout generated by TesTAR, and the ground-truth design. TesTAR consistently improves element alignment, visual balance, and text overlap resolution over the baseline.}
    \label{fig:qsamples}
\end{figure*}

\subsection{Refinement On Graphic Design Benchmarks}
\label{sec:refinement}
\paragraph{Setup.}
We apply TesTAR on top of independently pre-trained content-aware layout generators to test generalization across models and domains. AesthetiQ~\cite{patnaik2025aesthetiqenhancinggraphiclayout} and i-Design~\cite{patnaik2026idesign} are evaluated on a filtered test set of 500 templates from Crello~\cite{yamaguchi2021canvasvaelearninggeneratevector} and from WebUI~\cite{wu2023webui}, a mobile/web UI layout dataset structurally distinct from Crello and CGL's advertisement-poster layouts, included to test domain transferability. PosterLLaMA~\cite{seol2024posterllamabridgingdesignability} and PosterLLaVA~\cite{yang2024posterllavaconstructingunifiedmultimodal} are evaluated on 500 samples from the CGL~\cite{ijcai2022p692} test set. LaDeCo~\cite{lin2024elementsdesignlayeredapproach} is evaluated on the same 500-template Crello subset; unlike the single-pass autoregressive generators above, LaDeCo generates layouts iteratively, and its inclusion tests whether TesTAR generalizes to iterative generation paradigms as well (Suppl.~\ref{sec:ladeco_supp}). For every base generator we report both its initial (unrefined) generation and its refined counterpart, denoted with a \textbf{-R} suffix.

\paragraph{Evaluation.}
We evaluate every configuration under three judges and mIoU. JADE (ours) is the model TesTAR is directly optimized against; GPT-5.4 is identified by DesignSense as the strongest available off-the-shelf evaluator among general-purpose MLLMs~\cite{gopal2026designsensehumanpreferencedataset}, and, being independent of JADE's training. GPT-o3 is included primarily for comparability with prior work that commonly benchmarks against it, despite its comparatively low human agreement (Table~\ref{tab:score_diff_corr}). For each judge we report win rate against the human-designed ground truth, both initial-vs-GT and refined-vs-GT, alongside mIoU, which measures geometric fidelity to the ground-truth layout independent of aesthetic judgment (Suppl. ~\ref{sec:metric_defs}). Table~\ref{tab:main_results} reports all four metrics for every configuration. TesTAR yields consistent gains from each unrefined row to its \textbf{-R} counterpart across backbones and datasets. Under GPT-5.4, i-Design gains \textbf{14\%} on Crello, while PosterLLaVA and PosterLLaMA gain \textbf{9\%} and \textbf{13\%} on CGL, respectively. Moreover, i-Design achieves an \textbf{18\%} improvement on WebUI without prior WebUI training, demonstrating cross-domain generalization (qualitative samples in Suppl.~\ref{sec:generalization_supp}). Conversely, the notable improvements on CGL for both PosterLLaVA and PosterLLaMA under JADE indicates over-optimisation. We also note the mIoU drops for PosterLLaVA after refinement (34.49 to 24.81). Both these cases are analyzed in (Suppl.~\ref{sec:miou_drop_supp}).
Since LaDeCo relies on an iterative multi-turn generation framework, adapting it to our test-time formulation yielded modest gains. Extending our framework to support multi-turn iterative generators remains future work.

\begin{table}[t]
\small
\setlength{\tabcolsep}{1mm}
\centering
\begin{tabular}{lcccc}
\toprule
Method & JADE(\%) & GPT-5.4(\%) & GPT-o3(\%) & mIoU \\
\midrule
\multicolumn{5}{c}{\textit{Crello}} \\
AesthetiQ     & 1.24 & 13.36 & 12.12 & 34.35 \\
AesthetiQ-R   & \textbf{4.98} & \textbf{23.80} & \textbf{22.03} & \textbf{37.01} \\
i-Design      & 4.20 & 24.28 & 20.80 & 37.15 \\
i-Design-R    & \textbf{17.46} & \textbf{38.65} & \textbf{31.58} & \textbf{40.04} \\
LaDeCo$^\dagger$   & 14.41 & 26.43 & 28.05 & 43.72 \\
LaDeCo-R$^\dagger$ & \textbf{20.65} & \textbf{27.74} & \textbf{29.25} & \textbf{44.36} \\
\midrule
\multicolumn{5}{c}{\textit{CGL}} \\
PosterLLaVA   & 9.20 & 17.76 & 14.87 & \textbf{34.49} \\
PosterLLaVA-R & \textbf{64.40} & \textbf{26.40} & \textbf{26.20} & 24.81 \\
PosterLLaMA   & 5.70 & 8.78 & 8.48 & 15.16 \\
PosterLLaMA-R & \textbf{30.05} & \textbf{21.26} & \textbf{17.56} & \textbf{17.96} \\
\midrule
\multicolumn{5}{c}{\textit{WebUI}} \\
AesthetiQ     & 3.91 & 4.19 & 3.71 & 8.70 \\
AesthetiQ-R   & \textbf{9.72} & \textbf{4.45} & \textbf{4.51} & \textbf{10.84} \\
i-Design      & 6.61 & 7.30 & 5.61 & 17.84 \\
i-Design-R    & \textbf{42.79} & \textbf{25.56} & \textbf{21.44} & \textbf{22.85} \\
\bottomrule
\end{tabular}
\caption{Refinement results on three datasets with five independently trained base generators. \textit{-R} is the same generator with TesTAR (ours; Section~\ref{sec:rl}). JADE, GPT-5.4 and GPT-o3 columns are the \% of samples where that judge prefers the layout over the human-designed ground truth; mIoU (\%) is fidelity to ground-truth placement. Bold is the better of each base/-R pair. $^\dagger$LaDeCo refines iteratively, so the procedure differs (Suppl.~\ref{sec:ladeco_supp}).}
\label{tab:main_results}
\end{table}

\subsection{Effect of Judge Quality on Refinement}
\label{sec:judge_refinement}

\begin{figure}[t]
\centering
\small
\includegraphics[width=0.95\linewidth]{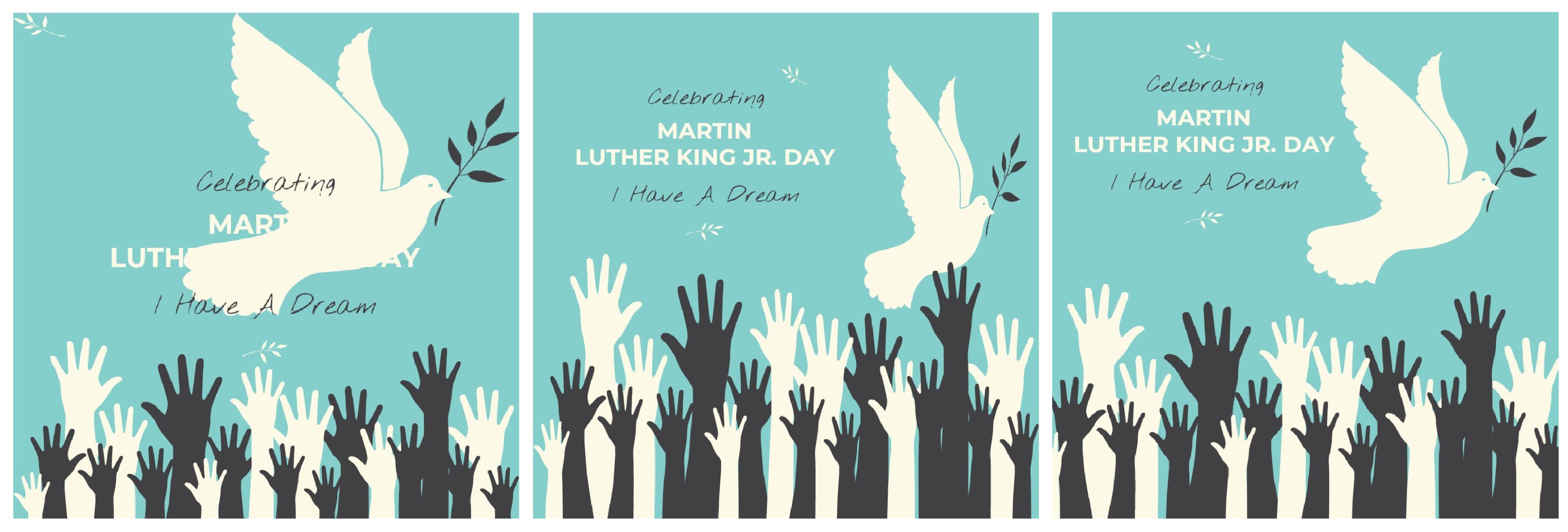}
\vspace{4pt}

\begin{promptbox}
\textbf{SCORING\_SYSTEM} = (
    You are a graphic layout design quality evaluator. Rate designs based on: alignment of elements, absence of overlap, balanced spacing and margins, visual hierarchy, element distribution, correct proportions (no distortion), and low content density.
)\\[2pt]
\textbf{SCORING\_USER} = (
    Rate the quality of this graphic layout design on a scale from 0 to 100 based on: 
    1.~Alignment, 2.~Overlap, 3.~Spacing \& Margins, 4.~Visual Hierarchy, 5.~Element Distribution, 6.~Proportions, 7.~Content Density.
    Return answer in format: Reason: <reason> | Score: <0-100>
)\\[2pt]
\textbf{FEWSHOT\_20} = \textit{[Image: Low-Quality Layout]} $\rightarrow$ 
\textbf{Reason}: Elements severely misaligned with heavy overlap and crowded regions. No clear hierarchy; text is distorted. | \textbf{Score}: 20\\[2pt]
\textbf{FEWSHOT\_50} = \textit{[Image: Moderate Layout]} $\rightarrow$ 
\textbf{Reason}: Moderate quality; some alignment and spacing issues, but basic structure is present. | \textbf{Score}: 50\\[2pt]
\textbf{FEWSHOT\_90} = \textit{[Image: High-Quality Layout]} $\rightarrow$ 
\textbf{Reason}: Excellent layout; elements well-aligned on a clear grid, minimal overlap, balanced white space. | \textbf{Score}: 90
\end{promptbox}
\vspace{-6pt}
\caption{The few-shot MLLM judge prompt and exemplar layouts used for reward scoring during evaluation in Section~\ref{sec:judge_refinement}.}
\label{fig:few_shot_judge_prompt}
\end{figure}

\paragraph{Setup.}
Any scalar-scoring judge can in principle be substituted for JADE inside the TesTAR loop without changing the noise-injection mechanism. To isolate JADE's contribution, we refine i-Design generations on a random 100-sample subset of Crello, swapping only the reward model $\mathcal{J}$. We refine using JADE, three general-purpose judges (GPT-5.4, Claude-Sonnet-4.6, and GPT-4o-mini) each prompted with a fixed few-shot judge prompt (Figure~\ref{fig:few_shot_judge_prompt}) to return a numeric aesthetic score, and HPSv3. All other components are held fixed, so any difference in refinement quality is attributable to the reward model alone. This experiment complements Section~\ref{sec:human_agreement} which measures whether a judge's \emph{static} scoring agrees with human preference in isolation, while this section measures whether using that judge as a \emph{live RL reward} produces better refinement outcomes downstream.

\paragraph{Evaluation.}
We evaluate policy runs using our two most human-aligned judges from Table~\ref{tab:score_diff_corr}: JADE and GPT-5.4. Diagonal entries in Table~\ref{tab:judge_reward_ablation} denote self-evaluation setups ($\dagger$), which are susceptible to reward hacking as RL policy optimization exploits judge-specific blind spots. Rather than viewing diagonal scores in isolation, the primary informative signal is the performance gap between self-evaluation ($\dagger$) and cross-evaluation under an unseen judge. As reported in Table~\ref{tab:judge_reward_ablation}, JADE achieves a $13pp$ higher win rate than GPT-5.4 despite potential self-evaluation reward hacking, highlighting its strength as a reward model and a layout judge. Qualitatively, general-purpose MLLMs exhibit notable blind spots in design aesthetic understanding, yielding inflated rewards during TesTAR optimization that lead to suboptimal visual convergence.

\begin{table}[t]
\small
\setlength{\tabcolsep}{1.5mm}
\centering
\begin{tabular}{lcc}
\toprule
Reward model & JADE(\%) & GPT-5.4(\%) \\
\midrule
JADE (ours)       & \textbf{11}$^\dagger$ & \textbf{35} \\
GPT-5.4           & 6  & \ \ 22$^\dagger$ \\
Claude-Sonnet-4.6 & 2  & 20 \\
GPT-4o-mini       & 4  & 23 \\
HPSv3             & 5  & 28 \\
\bottomrule
\end{tabular}
\caption{Effect of reward-model choice on refinement (i-Design on Crello). Columns are JADE and GPT-5.4 win rates (as in Table~\ref{tab:score_diff_corr}). $^\dagger$Reward model equals the judge, so scores may be inflated by reward hacking.}
\label{tab:judge_reward_ablation}
\end{table}



\subsection{Noise Injection and Initialization Analysis}
\label{sec:noising}
\paragraph{Setup.}
This ablation investigates the optimal target and strategy for noise injection within the TesTAR framework. Specifically, we evaluate three primary axes: (i) input targets, comparing noise applied solely to the canvas image $I_c$ versus all visual elements; (ii) architectural targets, comparing canvas-level perturbation against noise injected directly into the ViT or LLM embedding spaces; and (iii) initialization schemes for the canvas perturbation tensor $\xi_\phi$ prior to RL optimization.initialization schemes are evaluated at blank canvas, uniform random noise across the full canvas, and $\xi$ initialised as 5 Gaussian blobs ($\sigma=0.08$); Adam then updates every pixel with no mask, clipping only $I_c+\xi$ to $[0,1]$. Table~\ref{tab:noising_ablation} reports evaluation results on the Crello benchmark using the i-Design setting from Section~\ref{sec:refinement}.
\paragraph{Evaluation.}

As summarized in Table~\ref{tab:noising_ablation} restricting pixel refinement strictly to the canvas image significantly outperforms perturbing all visual elements, achieving $17.46\%$ on JADE while avoiding the degraded designs generated by element-level noise ($2.67\%$). Furthermore, while latent token noising at intermediate Vision Encoder layers (L12, L18) yielded competitive results, canvas-level pixel noise provides superior steering efficacy. Perturbing LLM latent tokens destabilizes generation, yielding invalid output tokens, whereas updating all generator weights $G_\theta$ incurs over $3.4\times$ the computational cost of canvas-only steering ($1735.8$ TFLOPs vs. $498.2$ TFLOPs) without inference stability guarantees. Furthermore, we find a degradation in quality on comparing initial generations from i-Design with the ones refined using weights fine-tuning ($-1.79pp$).
Finally, evaluating canvas initialization strategies demonstrates that Gaussian noise initialization delivers the highest JADE alignment ($17.46\%$), making it a reasonable choice for parameter-efficient test-time steering. Furthermore, on a 100-template Crello subset under an equal budget of $70 \times 20$ rollouts, RL-optimized canvas noise outperforms unoptimized Gaussian/Uniform noise baselines and gradient-free Best-of-$N$ sampling, with metrics improving steadily across optimization epochs (Suppl.\ref{sec:rollout_budget_supp}).




\begin{table}[t]
\small
\setlength{\tabcolsep}{1mm}
\centering
\begin{tabular}{lccc}
\toprule
Noising medium & \textbf{JADE}$\uparrow$ & \textbf{GPT-5.4}$\uparrow$ & \textbf{TFLOPs}$\downarrow$ \\
\midrule
\multicolumn{4}{l}{\textbf{Pixel refinement}} \\
\quad Blank canvas & 14.89 & 35.97 & 498.2 \\
\quad All visual elements & 2.67 & 23.19 & 500.5 \\
\multicolumn{4}{l}{\textbf{Latent-token refinement}} \\
\quad Vision encoder (L12) & 14.08 & 37.43 & 497.8 \\
\quad Vision encoder (L18) & 14.05 & 35.77 & 498.0 \\
\quad LLM$^*$ & -- & -- & 497.5 \\
\multicolumn{4}{l}{\textbf{Unfrozen weights, $G_\theta$}} \\
\quad All weights & 2.41 & 10.81 & 1735.8 \\
\midrule
\multicolumn{4}{l}{\textbf{Canvas-only initialization}} \\
\quad Uniform (whole canvas) & 16.40 & \textbf{39.08} & 498.2 \\
\quad Gaussian (ours) & \textbf{17.46} & 38.65 & 498.2 \\
\bottomrule
\end{tabular}
\caption{Noising medium: ablation of where the perturbation $\xi$ is applied and how the canvas perturbation is initialized before RL, on Crello/i-Design (Section~\ref{sec:refinement}). JADE and GPT-5.4 (\%) are win rates; compute per step is in TFLOPs (Suppl.~\ref{sec:compute_supp}). $^*$Noising LLM tokens at any layer was highly destabilising and produced invalid output tokens.}
\label{tab:noising_ablation}
\end{table}

\subsection{Human agreement of JADE}
\label{sec:human_agreement}

\begin{table}[t]
\small
\setlength{\tabcolsep}{0.6mm}
\centering
\begin{tabular}{l@{\hspace{4pt}}ccc@{\hspace{4pt}}ccc@{\hspace{4pt}}ccc}
\toprule
 & \multicolumn{3}{c}{Crello} & \multicolumn{3}{c}{CGL} & \multicolumn{3}{c}{WebUI} \\
\cmidrule(lr){2-4} \cmidrule(lr){5-7} \cmidrule(lr){8-10}
Judge & $\rho$ & $r$ & $\tau$ & $\rho$ & $r$ & $\tau$ & $\rho$ & $r$ & $\tau$ \\
\midrule
JADE (ours)  & \textbf{.744} & \textbf{.739} & \textbf{.555} & \textbf{.725} & \textbf{.718} & \textbf{.542} & .710 & .692 & .528 \\
HPSv3        & .493 & .390 & .351 & \underline{.668} & .647 & .486 & .612 & .583 & .442 \\
Qwen3.5-27B  & .597 & .587 & .458 & .661 & \underline{.673} & \underline{.521} & \textbf{.850} & \underline{.845} & \textbf{.715} \\
Gemma-4-31B  & .382 & .381 & .289 & .529 & .549 & .412 & .759 & .762 & .621 \\
GPT o3       & .566 & .565 & .432 & .630 & .639 & .490 & .838 & .842 & .698 \\
GPT-5.4      & \underline{.634} & \underline{.643} & \underline{.490} & .651 & .640 & .512 & .811 & .807 & .663 \\
Sonnet-4.6   & .594 & .585 & .451 & .657 & .664 & .515 & \underline{.842} & \textbf{.848} & \underline{.699} \\
\bottomrule
\end{tabular}
\caption{Spearman $\rho$, Pearson $r$ and Kendall $\tau_b$ between each judge's score difference and the human Borda margin, pooled over the pairs $(L_\text{gt}, L_\text{init})$, $(L_\text{gt}, L_\text{refined})$ and $(L_\text{init}, L_\text{refined})$ (Suppl.~\ref{sec:human_study_supp}). Judges other than JADE and HPSv3 use Borda-aggregated scores from six pairwise comparisons per triplet (Setup). Bold: best per column; underline: second best.}
\label{tab:score_diff_corr}
\end{table}

\paragraph{Setup.}
We construct 300 evaluation samples, 100 each from Crello, CGL, and WebUI, drawn via representative stratified sampling so that each 100-template subset preserves the parent dataset's element-count and element-type distributions (Suppl.~\ref{sec:human_study_supp}). This serves two purposes at once: CGL and WebUI are both unseen by JADE at training time (Section~\ref{sec:perturbation}), testing domain generalization, while WebUI's structurally distinct web/mobile layouts additionally test generalization to a design domain unlike Crello and CGL's poster/advertisement layouts.
 
For every sampled template, we apply our test-time refinement procedure to the initial generation; i-Design~\cite{patnaik2026idesign} for Crello and WebUI, PosterLLaVA~\cite{yang2024posterllavaconstructingunifiedmultimodal} and PosterLLaMA~\cite{seol2024posterllamabridgingdesignability} (50 templates each) for CGL, yielding a triplet: the initial generation $L_\text{init}$, its refined counterpart $L_\text{refined}$, and the human-designed ground truth $L_\text{gt}$. We present all three layouts of a triplet together, labeled and position-randomized per trial to preserve blinding, and ask annotators to produce a strict rank ordering from best to worst using the criteria in Figure~\ref{fig:judge_prompt}. Since a full ranking over three items implies all three pairwise relations, this single judgment simultaneously yields the $(L_\text{init}, L_\text{gt})$, $(L_\text{refined}, L_\text{gt})$, and $(L_\text{init}, L_\text{refined})$ comparisons. The per-template consensus rank is taken via Borda count over all admitted annotator rankings for that dataset. Inter-annotator agreement within each panel was $W_\text{Crello} = 0.472$, $W_\text{CGL} = 0.512$, $W_\text{WebUI} = 0.682$ (Kendall's coefficient of concordance), upper-bounding how well any automatic judge's induced ranking can be expected to track the human consensus.

JADE and HPSv3 score each of the three layouts in a triplet independently, exactly as at training/inference time; every other judge in Table~\ref{tab:score_diff_corr} has no trusted native scoring behavior, so instead we pose all six ordered pairwise comparisons per triplet (each of the three unordered pairs shown in both orders, to cancel position bias) and convert its six win/loss calls into a per-layout score with the same Borda-count scheme used for the human consensus. Either way, every judge ends up with one scalar score per layout, directly comparable to the others (Suppl.~\ref{sec:human_study_supp}).
 
\paragraph{Annotator pool.}
Agreement rates are only meaningful if they reflect broad aesthetic preference rather than one narrow rater profile, so we engage annotators across three levels of design expertise-professional designers, design students, and non-design-background students-and apply post-hoc speed and agreement filters to drop insufficiently deliberate or crowd-incoherent raters. After filtering, 12 annotators remain for Crello, 10 for CGL, and 6 for WebUI (Suppl.~\ref{sec:human_study_supp}).
 
\paragraph{Win rates.}
Table~\ref{tab:winrate} recovers, from the consensus rank ordering, the human-preference win rate of the initial generation and the refined layout against ground truth, per dataset and in aggregate. The gap between the two rows isolates the improvement contributed by refinement, independent of the base generator's own quality. Since the same ranking also orders the refined layout against the initial generation directly, we separately note the refined-vs-initial win rate-71.5\% on Crello, 66.5\% on CGL, 85.5\% on WebUI, 74.5\% overall, thus confirming that refinement improves upon the base generator independent of any comparison to ground truth.

\begin{table}[t]
\small
\setlength{\tabcolsep}{1.5mm}
\centering
\begin{tabular}{lcccc}
\toprule
 & Crello & CGL & WebUI & Overall \\
\midrule
Initial vs.\ GT & 7 & 5.5 & 4.5 & 5.7 \\
Refined vs.\ GT & \textbf{21} & \textbf{10.5} & \textbf{20.5} & \textbf{17.3} \\
\bottomrule
\end{tabular}
\caption{Human-judged win rate (\%): share of triplets where the row layout ranks above ground truth in the consensus ordering of $(L_\text{init}, L_\text{refined}, L_\text{gt})$. Samples: 100 Crello and 100 WebUI (i-Design), and 100 CGL (50 PosterLLaVA, 50 PosterLLaMA).}
\label{tab:winrate}
\end{table}


\paragraph{Judge-human agreement.}
Table~\ref{tab:score_diff_corr} reports, for every judge, how well its per-layout scores agree with the human consensus, using three correlation coefficients between the judge's score difference and the human Borda-margin for every layout pair (Setup, above), each suited to a different use of the judge. \textbf{Spearman's $\rho$} captures how well the judge would rank candidates or pick a winner. \textbf{Pearson's $r$} correlates raw values, so it is the right lens when the score itself is consumed downstream (Section~\ref{sec:judge_refinement}). \textbf{Kendall's $\tau_b$} is the most literal "win/loss agreement" of the three and the most robust to a handful of extreme scores. Together they separate three distinct failure modes a judge can have: the wrong order, the right order but a miscalibrated scale, or noisy individual comparisons.

JADE attains the highest value on all three metrics on Crello and CGL by a clear margin over every other judge, indicating its scores track not just \emph{which} layout humans prefer but \emph{how strongly}. This is exactly the property Section~\ref{sec:judge_refinement} relies on when consuming JADE's raw score as an RL reward. 

While JADE shows consistent human agreement on WebUI, the pattern for other judges \textbf{reverses}: Qwen3.5-27B attains the highest Spearman $\rho$ (0.850) and Kendall $\tau$ (0.715), and Claude Sonnet 4.6 the highest Pearson $r$ (0.848), all above JADE's 0.710/0.528/0.692. One possible explanation is that WebUI's simpler, more compositionally regular layouts may produce starker score gaps that any judge can track, whereas JADE's edge on Crello and CGL instead comes from perturbation-trained sensitivity to subtler poster-aesthetic cues that general-purpose judges miss (Suppl.~\ref{sec:human_study_supp}). Controlled single-element displacement sweeps further confirm that JADE's mean score degrades monotonically with increasing spatial shift (Suppl.~6.2). 

\section{Conclusion}
\label{sec:conclusion}
We present TesTAR, a parameter-efficient test-time steering framework that enhances graphic layout generation through targeted pixel-space noise optimization guided by JADE, our custom layout aesthetic reward model. By optimizing canvas perturbations without updating backbone generator weights, TesTAR achieves state-of-the-art refinement quality at $3.4\times$ lower compute than full-weight test-time updates. Extensive evaluations across benchmark datasets demonstrate the strong generalization and efficiency of our inference-time steering approach. Furthermore, both quantitative metrics and human alignment studies confirm that JADE provides a highly reliable design scoring mechanism, outperforming several proprietary multimodal models. Finally, while TesTAR exhibits more modest gains when applied to existing iterative generation pipelines, extending parameter-efficient test-time steering to multi-turn autoregressive workflows remains a promising direction for future work.
\bibliography{aaai2027}

@article{goodfellow2014explaining,
  title={Explaining and harnessing adversarial examples},
  author={Goodfellow, Ian J and Shlens, Jonathon and Szegedy, Christian},
  journal={arXiv preprint arXiv:1412.6572},
  year={2014}
}

@article{iigaya2021aesthetic,
  title={Aesthetic preference for art can be predicted from a mixture of low-and high-level visual features},
  author={Iigaya, Kiyohito and Yi, Sanghyun and Wahle, Iman A and Tanwisuth, Koranis and O’Doherty, John P},
  journal={Nature Human Behaviour},
  volume={5},
  number={6},
  pages={743--755},
  year={2021},
  publisher={Nature Publishing Group UK London}
}

@misc{chen2024mllmasajudgeassessingmultimodalllmasajudge,
      title={MLLM-as-a-Judge: Assessing Multimodal LLM-as-a-Judge with Vision-Language Benchmark}, 
      author={Dongping Chen and Ruoxi Chen and Shilin Zhang and Yinuo Liu and Yaochen Wang and Huichi Zhou and Qihui Zhang and Yao Wan and Pan Zhou and Lichao Sun},
      year={2024},
      eprint={2402.04788},
      archivePrefix={arXiv},
      primaryClass={cs.CL},
      url={https://arxiv.org/abs/2402.04788}, 
}

@misc{gopal2026designsensehumanpreferencedataset,
      title={DesignSense: A Human Preference Dataset and Reward Modeling Framework for Graphic Layout Generation}, 
      author={Varun Gopal and Rishabh Jain and Aradhya Mathur and Nikitha SR and Sohan Patnaik and Sudhir Yarram and Mayur Hemani and Balaji Krishnamurthy and Mausoom Sarkar},
      year={2026},
      eprint={2602.23438},
      archivePrefix={arXiv},
      primaryClass={cs.CV},
      url={https://arxiv.org/abs/2602.23438}, 
}

@misc{ma2025hpsv3widespectrumhumanpreference,
      title={HPSv3: Towards Wide-Spectrum Human Preference Score}, 
      author={Yuhang Ma and Yunhao Shui and Xiaoshi Wu and Keqiang Sun and Hongsheng Li},
      year={2025},
      eprint={2508.03789},
      archivePrefix={arXiv},
      primaryClass={cs.CV},
      url={https://arxiv.org/abs/2508.03789}, 
}

@misc{xu2023imagerewardlearningevaluatinghuman,
      title={ImageReward: Learning and Evaluating Human Preferences for Text-to-Image Generation}, 
      author={Jiazheng Xu and Xiao Liu and Yuchen Wu and Yuxuan Tong and Qinkai Li and Ming Ding and Jie Tang and Yuxiao Dong},
      year={2023},
      eprint={2304.05977},
      archivePrefix={arXiv},
      primaryClass={cs.CV},
      url={https://arxiv.org/abs/2304.05977}, 
}

@misc{yamaguchi2021canvasvaelearninggeneratevector,
      title={CanvasVAE: Learning to Generate Vector Graphic Documents}, 
      author={Kota Yamaguchi},
      year={2021},
      eprint={2108.01249},
      archivePrefix={arXiv},
      primaryClass={cs.CV},
      url={https://arxiv.org/abs/2108.01249}, 
}

@misc{yang2024qwen2technicalreport,
      title={Qwen2 Technical Report}, 
      author={An Yang and Baosong Yang and Binyuan Hui and Bo Zheng and Bowen Yu and Chang Zhou and Chengpeng Li and Chengyuan Li and Dayiheng Liu and Fei Huang and Guanting Dong and Haoran Wei and Huan Lin and Jialong Tang and Jialin Wang and Jian Yang and Jianhong Tu and Jianwei Zhang and Jianxin Ma and Jianxin Yang and Jin Xu and Jingren Zhou and Jinze Bai and Jinzheng He and Junyang Lin and Kai Dang and Keming Lu and Keqin Chen and Kexin Yang and Mei Li and Mingfeng Xue and Na Ni and Pei Zhang and Peng Wang and Ru Peng and Rui Men and Ruize Gao and Runji Lin and Shijie Wang and Shuai Bai and Sinan Tan and Tianhang Zhu and Tianhao Li and Tianyu Liu and Wenbin Ge and Xiaodong Deng and Xiaohuan Zhou and Xingzhang Ren and Xinyu Zhang and Xipin Wei and Xuancheng Ren and Xuejing Liu and Yang Fan and Yang Yao and Yichang Zhang and Yu Wan and Yunfei Chu and Yuqiong Liu and Zeyu Cui and Zhenru Zhang and Zhifang Guo and Zhihao Fan},
      year={2024},
      eprint={2407.10671},
      archivePrefix={arXiv},
      primaryClass={cs.CL},
      url={https://arxiv.org/abs/2407.10671}, 
}

@misc{patnaik2025aesthetiqenhancinggraphiclayout,
      title={AesthetiQ: Enhancing Graphic Layout Design via Aesthetic-Aware Preference Alignment of Multi-modal Large Language Models}, 
      author={Sohan Patnaik and Rishabh Jain and Balaji Krishnamurthy and Mausoom Sarkar},
      year={2025},
      eprint={2503.00591},
      archivePrefix={arXiv},
      primaryClass={cs.CV},
      url={https://arxiv.org/abs/2503.00591}, 
}

@misc{yang2024posterllavaconstructingunifiedmultimodal,
      title={PosterLLaVa: Constructing a Unified Multi-modal Layout Generator with LLM}, 
      author={Tao Yang and Yingmin Luo and Zhongang Qi and Yang Wu and Ying Shan and Chang Wen Chen},
      year={2024},
      eprint={2406.02884},
      archivePrefix={arXiv},
      primaryClass={cs.CV},
      url={https://arxiv.org/abs/2406.02884}, 
}

@misc{seol2024posterllamabridgingdesignability,
      title={PosterLlama: Bridging Design Ability of Langauge Model to Contents-Aware Layout Generation}, 
      author={Jaejung Seol and Seojun Kim and Jaejun Yoo},
      year={2024},
      eprint={2404.00995},
      archivePrefix={arXiv},
      primaryClass={cs.CV},
      url={https://arxiv.org/abs/2404.00995}, 
}

@misc{inoue2023flexiblemultimodaldocumentmodels,
      title={Towards Flexible Multi-modal Document Models}, 
      author={Naoto Inoue and Kotaro Kikuchi and Edgar Simo-Serra and Mayu Otani and Kota Yamaguchi},
      year={2023},
      eprint={2303.18248},
      archivePrefix={arXiv},
      primaryClass={cs.CV},
      url={https://arxiv.org/abs/2303.18248}, 
}

@misc{wang2025segastepwiseevolutionparadigm,
      title={SEGA: A Stepwise Evolution Paradigm for Content-Aware Layout Generation with Design Prior}, 
      author={Haoran Wang and Bo Zhao and Jinghui Wang and Hanzhang Wang and Huan Yang and Wei Ji and Hao Liu and Xinyan Xiao},
      year={2025},
      eprint={2510.15749},
      archivePrefix={arXiv},
      primaryClass={cs.CV},
      url={https://arxiv.org/abs/2510.15749}, 
}

@misc{hsu2023posterlayoutnewbenchmarkapproach,
      title={PosterLayout: A New Benchmark and Approach for Content-aware Visual-Textual Presentation Layout}, 
      author={HsiaoYuan Hsu and Xiangteng He and Yuxin Peng and Hao Kong and Qing Zhang},
      year={2023},
      eprint={2303.15937},
      archivePrefix={arXiv},
      primaryClass={cs.CV},
      url={https://arxiv.org/abs/2303.15937}, 
}

@misc{chen2024alignedlayoutgenerationdiffusion,
      title={Towards Aligned Layout Generation via Diffusion Model with Aesthetic Constraints}, 
      author={Jian Chen and Ruiyi Zhang and Yufan Zhou and Rajiv Jain and Zhiqiang Xu and Ryan Rossi and Changyou Chen},
      year={2024},
      eprint={2402.04754},
      archivePrefix={arXiv},
      primaryClass={cs.CV},
      url={https://arxiv.org/abs/2402.04754}, 
}

@misc{li2024layoutditexploringcontentgraphicbalance,
      title={LayoutDiT: Exploring Content-Graphic Balance in Layout Generation with Diffusion Transformer}, 
      author={Yu Li and Yifan Chen and Gongye Liu and Fei Yin and Qingyan Bai and Jie Wu and Hongfa Wang and Ruihang Chu and Yujiu Yang},
      year={2024},
      eprint={2407.15233},
      archivePrefix={arXiv},
      primaryClass={cs.CV},
      url={https://arxiv.org/abs/2407.15233}, 
}

@misc{lin2023layoutprompterawakendesignability,
      title={LayoutPrompter: Awaken the Design Ability of Large Language Models}, 
      author={Jiawei Lin and Jiaqi Guo and Shizhao Sun and Zijiang James Yang and Jian-Guang Lou and Dongmei Zhang},
      year={2023},
      eprint={2311.06495},
      archivePrefix={arXiv},
      primaryClass={cs.CV},
      url={https://arxiv.org/abs/2311.06495}, 
}

@misc{hsu2025posterostructuringlayouttrees,
      title={PosterO: Structuring Layout Trees to Enable Language Models in Generalized Content-Aware Layout Generation}, 
      author={HsiaoYuan Hsu and Yuxin Peng},
      year={2025},
      eprint={2505.07843},
      archivePrefix={arXiv},
      primaryClass={cs.GR},
      url={https://arxiv.org/abs/2505.07843}, 
}

@misc{lin2024elementsdesignlayeredapproach,
      title={From Elements to Design: A Layered Approach for Automatic Graphic Design Composition}, 
      author={Jiawei Lin and Shizhao Sun and Danqing Huang and Ting Liu and Ji Li and Jiang Bian},
      year={2024},
      eprint={2412.19712},
      archivePrefix={arXiv},
      primaryClass={cs.CV},
      url={https://arxiv.org/abs/2412.19712}, 
}

@misc{horita2024retrievalaugmentedlayouttransformercontentaware,
      title={Retrieval-Augmented Layout Transformer for Content-Aware Layout Generation}, 
      author={Daichi Horita and Naoto Inoue and Kotaro Kikuchi and Kota Yamaguchi and Kiyoharu Aizawa},
      year={2024},
      eprint={2311.13602},
      archivePrefix={arXiv},
      primaryClass={cs.CV},
      url={https://arxiv.org/abs/2311.13602}, 
}

@misc{shi2026layoutcotunleashingdeepreasoning,
      title={LayoutCoT: Unleashing the Deep Reasoning Potential of Large Language Models for Layout Generation}, 
      author={Hengyu Shi and Junhao Su and Tianyang Han and Junfeng Luo and Jialin Gao},
      year={2026},
      eprint={2504.10829},
      archivePrefix={arXiv},
      primaryClass={cs.CV},
      url={https://arxiv.org/abs/2504.10829}, 
}

@misc{luera2025mllmuijudgebenchmarking,
      title={MLLM as a UI Judge: Benchmarking Multimodal LLMs for Predicting Human Perception of User Interfaces}, 
      author={Reuben A. Luera and Ryan Rossi and Franck Dernoncourt and Samyadeep Basu and Sungchul Kim and Subhojyoti Mukherjee and Puneet Mathur and Ruiyi Zhang and Jihyung Kil and Nedim Lipka and Seunghyun Yoon and Jiuxiang Gu and Zichao Wang and Cindy Xiong Bearfield and Branislav Kveton},
      year={2025},
      eprint={2510.08783},
      archivePrefix={arXiv},
      primaryClass={cs.HC},
      url={https://arxiv.org/abs/2510.08783}, 
}

@misc{li2019layoutgangeneratinggraphiclayouts,
      title={LayoutGAN: Generating Graphic Layouts with Wireframe Discriminators}, 
      author={Jianan Li and Jimei Yang and Aaron Hertzmann and Jianming Zhang and Tingfa Xu},
      year={2019},
      eprint={1901.06767},
      archivePrefix={arXiv},
      primaryClass={cs.CV},
      url={https://arxiv.org/abs/1901.06767}, 
}

@misc{jyothi2021layoutvaestochasticscenelayout,
      title={LayoutVAE: Stochastic Scene Layout Generation From a Label Set}, 
      author={Akash Abdu Jyothi and Thibaut Durand and Jiawei He and Leonid Sigal and Greg Mori},
      year={2021},
      eprint={1907.10719},
      archivePrefix={arXiv},
      primaryClass={cs.CV},
      url={https://arxiv.org/abs/1907.10719}, 
}

@misc{gupta2021layouttransformerlayoutgenerationcompletion,
      title={LayoutTransformer: Layout Generation and Completion with Self-attention}, 
      author={Kamal Gupta and Justin Lazarow and Alessandro Achille and Larry Davis and Vijay Mahadevan and Abhinav Shrivastava},
      year={2021},
      eprint={2006.14615},
      archivePrefix={arXiv},
      primaryClass={cs.CV},
      url={https://arxiv.org/abs/2006.14615}, 
}

@article{Yang_Huang_Lin_He_2023, title={Layout Generation as Intermediate Action Sequence Prediction}, volume={37}, url={https://ojs.aaai.org/index.php/AAAI/article/view/26277}, DOI={10.1609/aaai.v37i9.26277}, abstractNote={Layout generation plays a crucial role in graphic design intelligence. One important characteristic of the graphic layouts is that they usually follow certain design principles. For example, the principle of repetition emphasizes the reuse of similar visual elements throughout the design. To generate a layout, previous works mainly attempt at predicting the absolute value of bounding box for each element, where such target representation has hidden the information of higher-order design operations like repetition (e.g. copy the size of the previously generated element). In this paper, we introduce a novel action schema to encode these operations for better modeling the generation process. Instead of predicting the bounding box values, our approach autoregressively outputs the intermediate action sequence, which can then be deterministically converted to the final layout. We achieve state-of-the-art performances on three datasets. Both automatic and human evaluations show that our approach generates high-quality and diverse layouts. Furthermore, we revisit the commonly used evaluation metric FID adapted in this task, and observe that previous works use different settings to train the feature extractor for obtaining real/generated data distribution, which leads to inconsistent conclusions. We conduct an in-depth analysis on this metric and settle for a more robust and reliable evaluation setting. Code is available at this website.}, number={9}, journal={Proceedings of the AAAI Conference on Artificial Intelligence}, author={Yang, Huiting and Huang, Danqing and Lin, Chin-Yew and He, Shengfeng}, year={2023}, month={Jun.}, pages={10762–10770} }

@inproceedings{Kikuchi_2021, series={MM ’21},
   title={Constrained Graphic Layout Generation via Latent Optimization},
   url={http://dx.doi.org/10.1145/3474085.3475497},
   DOI={10.1145/3474085.3475497},
   booktitle={Proceedings of the 29th ACM International Conference on Multimedia},
   publisher={ACM},
   author={Kikuchi, Kotaro and Simo-Serra, Edgar and Otani, Mayu and Yamaguchi, Kota},
   year={2021},
   month=Oct, pages={88–96},
   collection={MM ’21} }

@article{yu2024posteragent,
  title={PosterAgent: Agentic Poster Generation via Stage-Aware Reinforcement Learning},
  author={Yu, Zhuocheng and Zhang, Feng and Li, Sujian and Jia, Kai},
  journal={OpenReview preprint},
  year={2024},
  url={https://openreview.net/forum?id=ehKGFkxIo7}
}

@inproceedings{ijcai2022p692,
  title     = {Composition-aware Graphic Layout GAN for Visual-Textual Presentation Designs},
  author    = {Zhou, Min and Xu, Chenchen and Ma, Ye and Ge, Tiezheng and Jiang, Yuning and Xu, Weiwei},
  booktitle = {Proceedings of the Thirty-First International Joint Conference on Artificial Intelligence, {IJCAI-22}},
  publisher = {International Joint Conferences on Artificial Intelligence Organization},
  pages     = {4995--5001},
  year      = {2022},
  doi       = {10.24963/ijcai.2022/692},
  url       = {https://doi.org/10.24963/ijcai.2022/692}
}

@article{wu2023webui, 
    title={WebUI: A Dataset for Enhancing Visual UI Understanding with Web Semantics}, 
    author={Jason Wu and Siyan Wang and Siman Shen and Yi-Hao Peng and Jeffrey Nichols and Jeffrey Bigham}, 
    journal={ACM Conference on Human Factors in Computing Systems (CHI)}, 
    year={2023}
}

@inproceedings{patnaik2026idesign,
  author    = {Patnaik, Sohan and Jain, Rishabh and Krishnamurthy, Balaji and Sarkar, Mausoom},
  title     = {i-Design: Step-by-Step Graphic Layout Design with Progressive Aesthetic Policy Optimization},
  booktitle = {Computer Vision -- ECCV 2026: 19th European Conference, Malmö, Sweden, September 8--12, 2026, Proceedings, Part XX},
  year      = {2026},
  publisher = {Springer}
}

@article{REINFORCE,
author = {Williams, Ronald J.},
title = {Simple Statistical Gradient-Following Algorithms for Connectionist Reinforcement Learning},
year = {1992},
issue_date = {May 1992},
publisher = {Kluwer Academic Publishers},
address = {USA},
volume = {8},
number = {3–4},
issn = {0885-6125},
url = {https://doi.org/10.1007/BF00992696},
doi = {10.1007/BF00992696},
journal = {Mach. Learn.},
month = may,
pages = {229–256},
numpages = {28}
}

@article{zhu2025internvl3exploringadvancedtraining,
  title={InternVL3: Exploring Advanced Training and Test-Time Recipes for Open-Source Multimodal Models},
  author={Zhu, Jinguo and Wang, Weiyun and Chen, Zhe and Liu, Zhaoyang and Ye, Shenglong and Gu, Lixin and Tian, Hao and Duan, Yuchen and Su, Weijie and Shao, Jie and others},
  journal={arXiv preprint arXiv:2504.10479},
  year={2025}
}

@inproceedings{liu2023visualinstructiontuning,
  title={Visual Instruction Tuning},
  author={Liu, Haotian and Li, Chunyuan and Wu, Qingyang and Lee, Yong Jae},
  booktitle={Advances in Neural Information Processing Systems},
  editor={A. Oh and T. Naumann and A. Globerson and K. Saenko and M. Hardt and S. Levine},
  pages={34892--34916},
  publisher={Curran Associates, Inc.},
  volume={36},
  year={2023}
}

@inproceedings{forouzandehmehr2025calragretrievalaugmentedmultiagent,
  title={CAL-RAG: Retrieval-Augmented Multi-Agent Generation for Content-Aware Layout Design},
  author={Forouzandehmehr, Najmeh and Yousefi Maragheh, Reza and Kollipara, Sriram and Zhao, Kai and Biswas, Topojoy and Korpeoglu, Evren and Achan, Kannan},
  booktitle={Proceedings of the Workshop on Generative Information Retrieval (GENNEXT@SIGIR'25)},
  address={Padua, Italy},
  year={2025}
}

@misc{wang2025attentionvisionlanguagemodel,
      title={Attention! Your Vision Language Model Could Be Maliciously Manipulated}, 
      author={Xiaosen Wang and Shaokang Wang and Zhijin Ge and Yuyang Luo and Shudong Zhang},
      year={2025},
      eprint={2505.19911},
      archivePrefix={arXiv},
      primaryClass={cs.CV},
      url={https://arxiv.org/abs/2505.19911}, 
}

@misc{elsayed2018adversarialreprogrammingneuralnetworks,
      title={Adversarial Reprogramming of Neural Networks}, 
      author={Gamaleldin F. Elsayed and Ian Goodfellow and Jascha Sohl-Dickstein},
      year={2018},
      eprint={1806.11146},
      archivePrefix={arXiv},
      primaryClass={cs.LG},
      url={https://arxiv.org/abs/1806.11146}, 
}

@misc{bahng2022exploringvisualpromptsadapting,
      title={Exploring Visual Prompts for Adapting Large-Scale Models}, 
      author={Hyojin Bahng and Ali Jahanian and Swami Sankaranarayanan and Phillip Isola},
      year={2022},
      eprint={2203.17274},
      archivePrefix={arXiv},
      primaryClass={cs.CV},
      url={https://arxiv.org/abs/2203.17274}, 
}

@misc{shu2022testtimeprompttuningzeroshot,
      title={Test-Time Prompt Tuning for Zero-Shot Generalization in Vision-Language Models}, 
      author={Manli Shu and Weili Nie and De-An Huang and Zhiding Yu and Tom Goldstein and Anima Anandkumar and Chaowei Xiao},
      year={2022},
      eprint={2209.07511},
      archivePrefix={arXiv},
      primaryClass={cs.CV},
      url={https://arxiv.org/abs/2209.07511}, 
}

@misc{deng2022rlpromptoptimizingdiscretetext,
      title={RLPrompt: Optimizing Discrete Text Prompts with Reinforcement Learning}, 
      author={Mingkai Deng and Jianyu Wang and Cheng-Ping Hsieh and Yihan Wang and Han Guo and Tianmin Shu and Meng Song and Eric P. Xing and Zhiting Hu},
      year={2022},
      eprint={2205.12548},
      archivePrefix={arXiv},
      primaryClass={cs.CL},
      url={https://arxiv.org/abs/2205.12548}, 
}

@misc{tang2024inferencetimealignmentdiffusionmodels,
      title={Inference-Time Alignment of Diffusion Models with Direct Noise Optimization}, 
      author={Zhiwei Tang and Jiangweizhi Peng and Jiasheng Tang and Mingyi Hong and Fan Wang and Tsung-Hui Chang},
      year={2024},
      eprint={2405.18881},
      archivePrefix={arXiv},
      primaryClass={cs.LG},
      url={https://arxiv.org/abs/2405.18881}, 
}

@misc{eyring2024renoenhancingonesteptexttoimage,
      title={ReNO: Enhancing One-step Text-to-Image Models through Reward-based Noise Optimization}, 
      author={Luca Eyring and Shyamgopal Karthik and Karsten Roth and Alexey Dosovitskiy and Zeynep Akata},
      year={2024},
      eprint={2406.04312},
      archivePrefix={arXiv},
      primaryClass={cs.CV},
      url={https://arxiv.org/abs/2406.04312}, 
}

@misc{wallace2023endtoenddiffusionlatentoptimization,
      title={End-to-End Diffusion Latent Optimization Improves Classifier Guidance}, 
      author={Bram Wallace and Akash Gokul and Stefano Ermon and Nikhil Naik},
      year={2023},
      eprint={2303.13703},
      archivePrefix={arXiv},
      primaryClass={cs.CV},
      url={https://arxiv.org/abs/2303.13703}, 
}


\clearpage
\section{Technical Supplementary Material}
\label{sec:technical_supplement}
The supplementary document contains details pertaining to data generation, additional experiments and hyperparameter choice necessary for reproducibility. In the following section we first discuss the perturbation engine that forms the core of our data generation process in detail.
\subsection{Perturbation Engine}
\label{sec:perturbation}

Collecting human aesthetic preference labels at scale is prohibitively expensive~\cite{gopal2026designsensehumanpreferencedataset}. Instead, we construct a \textit{PerturbationEngine} $\psi$ that synthesizes degraded layouts from real ones, yielding a continuous quality axis without any human annotation.

We build $\psi$ on the Crello dataset~\cite{yamaguchi2021canvasvaelearninggeneratevector} which contains $~19k$ diverse posters, documents and advertisement training layouts. For a layout with $N$ elements, $\psi (N)$ defines a set of perturbations parameterized by a scalar degree $\delta \in (-1, 1) \text{ s.t } \delta \neq 0$ , controlling the severity of the distortion. To ensure that all operations remain geometry-uniform, text elements are first rasterized to images prior to perturbation, allowing them to be manipulated identically to non-text elements. 

The perturbation family spans both continuous geometric transformations and discrete structural edits. The geometric transformations include independent and joint scaling operations \textit{Scale Height, Scale Width, and Scale Height-Width} each of which resizes an element by a factor of $(1+\delta) \in (0,2)$ of the original height/width. The joint variant preserves aspect ratio, while the independent variants do not. Analogously, \textit{Translate Height, Translate Width, and Translate Height-Width} shifts an element's center along the Y-axis, X-axis, or both by $\delta \times H_c$ and $\delta \times W_c$ respectively, where $H_c$ and $W_c$ denote canvas height and width; thus, moving the element a fraction up/down and right/left (positive and negative $\delta$ respectively).  Complementing these continuous transformations, three discrete structural perturbations probe robustness to compositional changes. \textit{Text Removal} deletes a randomly selected text element, \textit{Figure Removal} deletes a randomly selected non-text element, and \textit{Swap Elements} exchanges the centers of two randomly chosen elements.

Because any introduced perturbation moves a sample away from its human-designed ground-truth layout, each perturbed sample serves as a negative example for JADE. Using $\psi$, we construct a large-scale synthetic dataset ($~350k$ pairs) built by exhaustively sampling the perturbation degree $\delta \in (-1, 1)$ and the number of perturbed elements $n \in (0, 7)$. Each original layout ($I^+$) is paired with its perturbed counterpart ( $I^-_\delta$) to form a (good, bad) sample pair, and these pairs are used to train our judge to discriminate between well-formed and degraded layouts.

\subsection{Objective Judge Consistency Test}
\label{sec:judge_consistency_supp}
To probe whether JADE's aesthetic scores track \emph{objective} degradation rather than superficial image statistics, we construct a controlled monotonicity test: starting from each human-designed ground-truth layout, we generate progressively worse variants using the perturbation engine $\psi$ (Section~\ref{sec:perturbation}) at three fixed severity/corruption settings - \textit{var1} (medium severity, position + scale), \textit{var2} (high severity, position + scale), and \textit{var3} (high severity, position + a missing element); Table~\ref{tab:severity_defs} gives the exact numeric range sampled for each issue type and severity level. Because each variant is constructed to be strictly worse than the ground truth by design, any judge that scores a corrupted variant \emph{above} the ground truth has committed an \textbf{inversion} - an objective scoring failure independent of subjective aesthetic taste. We run this test on 524 held-out Crello templates for JADE and, as a general-purpose comparison point, GPT-5.4.
 
\begin{table*}[t]
\centering
\begin{tabular}{lcccl}
\toprule
Issue & Low & Medium & High & Unit \\
\midrule
Position & (0.02, 0.09) & (0.10, 0.19) & (0.20, 0.29) & fraction of element size \\
Scale & (0.55, 1.45) & (0.30, 1.70) & (0.15, 1.85) & scale factor (1.0 = no change) \\
Missing & (1, 1) & (2, 2) & (3, 4) & \# elements removed \\
\bottomrule
\end{tabular}
\caption{Severity-level definitions for each corruption issue type used in the objective judge consistency test. \textit{var1} and \textit{var2} (Table~\ref{tab:judge_inversions}) draw from the Position and Scale rows at medium and high severity respectively; \textit{var3} draws from the high-severity Position and Missing rows. Rotate and Text scale are not exercised by \textit{var1--var3}.}
\label{tab:severity_defs}
\end{table*}
 
Table~\ref{tab:judge_inversions} reports the inversion rate and the average score delta ($\Delta = \text{score}_\text{corrupted} - \text{score}_\text{gt}$) for both judges at each severity level. JADE commits substantially fewer inversions than GPT-5.4 at every severity level. Notably, inversions decrease for \emph{both} judges as the corruption becomes more structurally obvious (var1 $\to$ var3), with the missing-element corruption (var3) being the easiest for either judge to catch. This pattern is consistent with judges relying at least partly on a fairly mechanistic view of aesthetics; coarse, structurally evident defects (a missing element) are easier to score correctly than subtler positional or scale perturbations; but JADE's advantage holds uniformly across all three severities rather than only on the most blatant corruptions, indicating it is not merely picking up the easy cases. Full per-template results, including rendered images and raw scores for every corruption variant, are provided as interactive HTML reports alongside this supplementary material.

\paragraph{Single-Element Displacement Sensitivity.}
To further isolate JADE's response to fine-grained spatial shifts without multi-element or scaling confounds, we perform a controlled displacement sweep on 100 Crello templates across 825 eligible elements (excluding 138 initially off-canvas or oversized elements). Each element is translated independently along four cardinal directions ($x^-$, $x^+$, $y^-$, $y^+$) across requested shift magnitudes from $0\%$ to $30\%$ of canvas dimensions, clamped to remain within canvas boundaries. As reported in Table~\ref{tab:displacement_sweep}, the mean JADE score drop relative to ground truth increases strictly monotonically at every tested displacement step. While individual element-direction trajectories exhibit local non-monotonicities due to contextual layout interactions (with $7.9\%$ of movable curves strictly non-increasing throughout), JADE reliably penalizes spatial misalignment in aggregate.

\begin{table}[t]
\small
\setlength{\tabcolsep}{1mm}
\centering
\begin{tabular}{ccc}
\toprule
Req.\ Shift & Eff.\ Shift & Mean JADE Drop $\uparrow$ \\
\midrule
0\%   & 0.00\%  & 0.000 \\
1\%   & 0.93\%  & 0.374 \\
2\%   & 1.86\%  & 0.958 \\
3\%   & 2.79\%  & 1.585 \\
5\%   & 4.58\%  & 2.586 \\
7.5\% & 6.74\%  & 3.430 \\
10\%  & 8.81\%  & 4.042 \\
15\%  & 12.69\% & 4.948 \\
20\%  & 16.27\% & 5.359 \\
30\%  & 22.48\% & 5.840 \\
\bottomrule
\end{tabular}
\caption{Single-element displacement sweep on 100 Crello templates (825 eligible elements shifted independently across $x^-$, $x^+$, $y^-$, $y^+$). Effective shift reflects boundary clamping; positive drop indicates a lower JADE score than ground truth.}
\label{tab:displacement_sweep}
\end{table}

\begin{table*}[t]
\centering
\begin{tabular}{lcccc}
\toprule
Variant & JADE inv. \(\%\) \ $\downarrow$ & JADE $\bar\Delta$ $\uparrow$ & GPT-5.4 inv. \(\%\) \ $\downarrow$ & GPT-5.4 $\bar\Delta$ $\uparrow$ \\
\midrule
var1: medium, pos.+scale & 6.1 & $-10.90$ & 13.4 & $-9.25$ \\
var2: high, pos.+scale & 3.8 & $-13.04$ & 11.1 & $-12.65$ \\
var3: high, pos.+missing & 0.6 & $-27.34$ & 3.6 & $-33.31$ \\
\bottomrule
\end{tabular}
\caption{\textbf{Objective judge consistency test.} Inversion rate (a corrupted layout scored above its own ground truth) and average score delta $\bar\Delta$, by corruption severity, for JADE and GPT-5.4 on 524 held-out Crello templates.}
\label{tab:judge_inversions}
\end{table*}

\subsection{mIoU Results Analysis}
\label{sec:miou_drop_supp}

\begin{figure*}[t]
    \centering
    \includegraphics[width=0.8\textwidth]{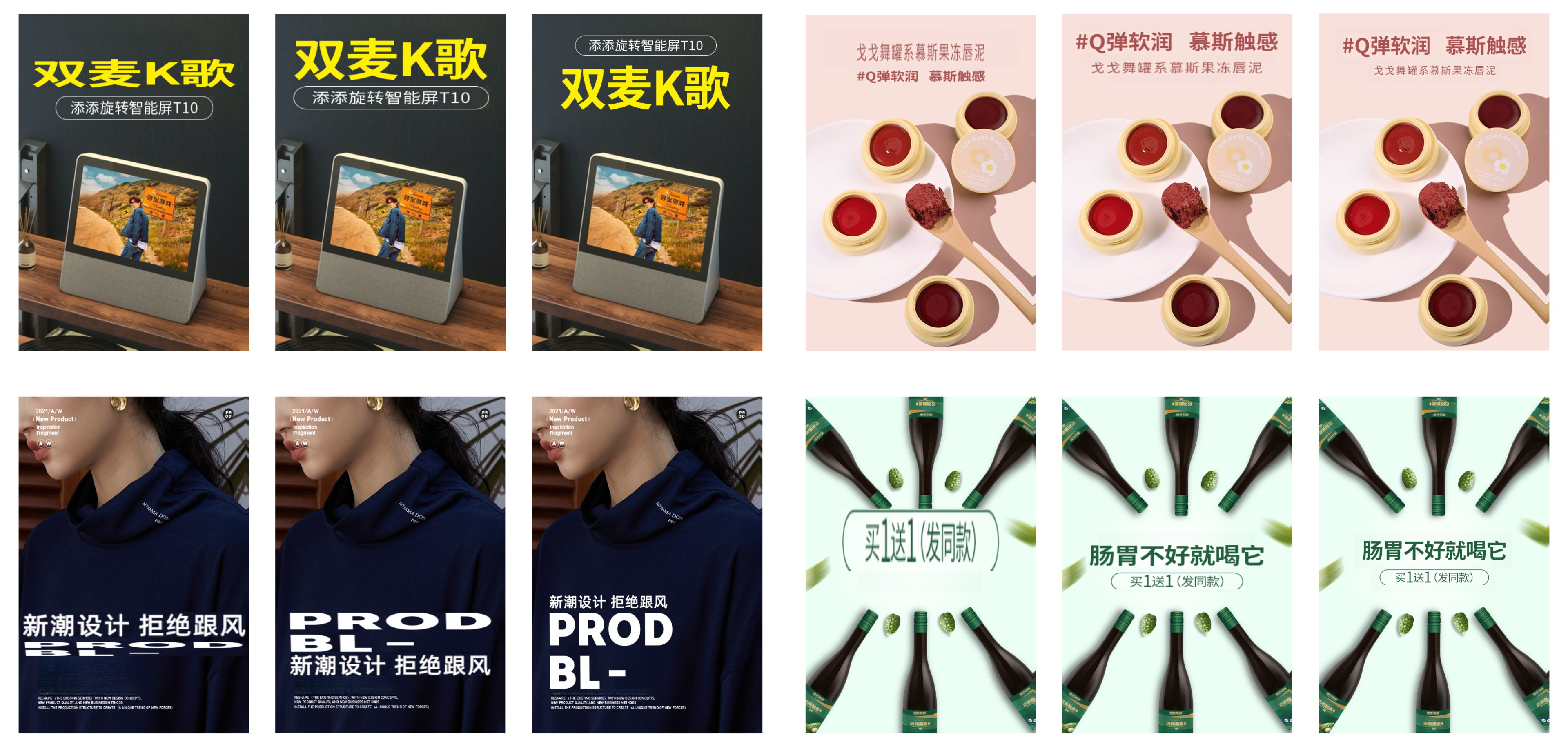}
    \caption{\small \textbf{Qualitative result from CGL test set.} From left to right for each sample: initial single-pass layout from PosterLLaMA, refined layout generated by TesTAR, and the ground-truth design. TesTAR consistently improves element alignment, visual balance, and text overlap resolution over the baseline.}
    \label{fig:cgl_qualitative_supp}
\end{figure*}

The mIoU drop observed for PosterLLaVA-R (34.49 $\to$ 24.81, Table~\ref{tab:main_results}) warrants interpretation rather than alarm. mIoU measures geometric proximity to a single held-out ground-truth layout, and this framing carries an implicit assumption that the ground truth is the uniquely correct arrangement of elements on the canvas. For most graphic design tasks, this assumption does not hold: a given set of elements admits many aesthetically valid arrangements, and any of them may score low IoU against the one human-created reference while still constituting a high-quality design. AesthetiQ and i-Design already surface this ambiguity on Crello, where their initial mIoU figures (34.35 and 37.15 respectively) sit well below ceiling despite both being purpose-built layout generators trained on the same distribution, that is, the ground truth is one point in a large space of valid layouts, not a target that any generator is expected to reproduce exactly. TesTAR compounds this further by design: the canvas noise $\xi$ steers the frozen generator away from the specific arrangement the base model was inclined to produce and toward a different arrangement that scores higher under JADE. If the base model's initial rollout happened to overlap well with the reference, optimization pressure from the aesthetic reward may move it to a geometrically distinct but qualitatively superior layout, and mIoU will fall as a consequence. The simultaneous jump across all three judges, JADE (9.20 $\to$ 64.40\%), GPT-5.4 (17.76 $\to$ 26.40\%), and GPT-o3 (14.87 $\to$ 26.20\%), alongside the improvement visible in the qualitative samples (Figure~\ref{fig:cgl_qualitative_supp}), confirms that the refined layouts are genuinely better designed, not merely different. This effect is particularly pronounced on CGL, which consists of e-commerce advertisement posters that admit a wide range of valid design hierarchies, for example, a headline can anchor the top, center, or bottom of the canvas; text blocks can float left or right of a product image; visual weight can be distributed in fundamentally different ways while remaining aesthetically coherent. There is no single correct placement, and the ground-truth reference captures only one designer's particular resolution of these choices.

mIoU should therefore be read as a distribution-fidelity metric rather than a design-quality metric; its drop also indicates that TesTAR is exploring the space of valid designs rather than regressing toward a unique ground truth as the win rate despite lower mIoU improves.

\subsection{Additional Experimental Details}
\label{sec:additional_exp}
\subsubsection{Metric Definitions}
\label{sec:metric_defs}
mIoU is computed as the mean IoU between each predicted element's bounding box and its matched ground-truth box, normalized by canvas dimensions.
 
Element Overlap (Ove) is the mean Intersection over Area (IoA) between all pairs of generated bounding boxes, excluding \texttt{Text}--\texttt{Underlay} pairs since underlays are designed to have text placed on top of them (lower is better). Alignment (Ali) checks, for every element, its six alignment axes (Left, Center-X, Right, Top, Center-Y, Bottom) against every other element's and the canvas margins; an element is "aligned" if any axis differs by less than $5$px from a match, and Ali is the \% of elements aligned with at least one other element or the canvas margins (higher is better). Both are adopted from~\cite{forouzandehmehr2025calragretrievalaugmentedmultiagent}, which also reports an Underlay (Und) score; we omit Und since the \texttt{Underlay} element type does not exist in Crello or WebUI.

\subsubsection{Comparison with SEGA}
\label{sec:sega_comparison}
Table~\ref{tab:sega_comparison} places our refined Ove/Ali values alongside SEGA~\cite{wang2025segastepwiseevolutionparadigm}. GT rows report ground-truth statistics computed directly on our evaluation subset (element-level for Crello); SEGA GT is the corresponding ground-truth statistic reported in~\cite{wang2025segastepwiseevolutionparadigm} (group-level for Crello), and the SEGA row is its reported model performance; both are taken as-is from the original paper as they have used a grouping and re-labeling heuristic that's not publicly available, and could not be reproduced.

\begin{table}[t]
\centering
\begin{tabular}{lcc}
\toprule
Method & Ove $\downarrow$ & Ali $\downarrow$ \\
\midrule
\multicolumn{3}{c}{\textit{CGL}} \\
SEGA GT & 0.0003 & 0.0023  \\
Element-wise GT & 0.0001 & 0.0020  \\
SEGA~\cite{wang2025segastepwiseevolutionparadigm} & 0.0017 & 0.0020  \\
PosterLLaMA-R (ours) & 0.0053 & 0.0005  \\
PosterLLaVA-R (ours) & \textbf{0.0005} & \textbf{0.0004}  \\
\midrule
\multicolumn{3}{c}{\textit{Crello}} \\
SEGA GT & 0.0116 & 0.0100  \\
Element-wise GT & 0.2034 & 0.0005  \\
SEGA~\cite{wang2025segastepwiseevolutionparadigm} & \textbf{0.0025} & 0.0095  \\
I-Design-R (ours) & 0.2374 & 0.0018  \\
AesthetiQ-R (ours) & 0.2684 & \textbf{0.0009}  \\
\bottomrule
\end{tabular}
\caption{Ove and Ali (PosterLayout~\cite{hsu2023posterlayoutnewbenchmarkapproach} definitions) for our refined generators versus SEGA~\cite{wang2025segastepwiseevolutionparadigm}. SEGA figures taken directly from the SEGA paper.}
\label{tab:sega_comparison}
\end{table}

\subsubsection{Training Hyperparameters}
\label{sec:hyperparams}
 
\paragraph{RL Optimization.} Table~\ref{tab:rl_hparams} lists the hyperparameters used for the test-time RL optimization described in Section~\ref{sec:rl}. At each optimization step we sample a \emph{group} of \texttt{reinforce\_k}$=20$ rollouts per canvas and compute the leave-one-out (RLOO) baseline within that group (Equation~\ref{eq:objective}), following the grouped-rollout training procedure of I-Design~\cite{patnaik2026idesign}.
 
\begin{table}[t]
\centering
\begin{tabular}{ll}
\toprule
Hyperparameter & Value \\
\midrule
Learning rate & 0.8 \\
Norm bound on $\xi$ (Epsilon) & None (1) \\
Total epochs & 70 \\
Rollouts per group (\texttt{reinforce\_k}) & 20 \\
Noise injection scope & canvas \\
Sampling temperature & 0.7 \\
Temperature schedule & cosine ($t_\text{start}=1.0$) \\
Max new tokens per rollout & 120 \\
Top-$p$ / Top-$k$ & 0.95 / 0 \\
Advantage baseline & RLOO \\
Advantage normalization & EMA ($\beta=0.9$) \\
Advantage clip & 5.0 \\
Log-prob reduction & mean \\
ViT input size & 448 \\
Optimizer & Adam \\
\bottomrule
\end{tabular}
\caption{RL optimization hyperparameters (Section~\ref{sec:rl}).}
\label{tab:rl_hparams}
\end{table}

\paragraph{JADE Training.} Table~\ref{tab:jade_hparams} lists the hyperparameters used to train JADE (Section~\ref{sec:jade_training}) on the Bradley-Terry objective (Equation~\ref{eq:bt_loss}).
Figure~\ref{fig:judge_prompt} shows the prompt used for scoring.

\begin{table}[t]
\centering
\begin{tabular}{ll}
\toprule
Hyperparameter & Value \\
\midrule
Backbone & Qwen2-VL-7B-Instruct \\
Fine-tuning & full, no LoRA \\
Reward head & RankNet, dim 2, special token \\
Loss & Bradley-Terry, hard labels \\
Confidence threshold & 1 \\
Image resolution (px) & 50176--602112 \\
Batch size & 1 ($\times4$ grad-accum) \\
Epochs & 1 \\
Learning rate & $2\times10^{-6}$ \\
LR schedule & constant + warmup (0.05) \\
Precision & bf16 \\
Attention implementation & FlashAttention-2 \\
Distributed training & DeepSpeed ZeRO-2 \\
\bottomrule
\end{tabular}
\caption{JADE training hyperparameters (Section~\ref{sec:jade_training}).}
\label{tab:jade_hparams}
\end{table}

\begin{figure}[t]
\centering
\begin{promptbox}
You are a design quality judge. You are given a template design.\\
Evaluate the aesthetic quality of this template based on the following criteria:\\
1. Visual appeal: Use of color harmony, typography, contrast, and visual hierarchy.\\
2. Spacing and alignment: Even spacing, consistent margins, and proper alignment of elements.\\
3. Element clarity: Absence of overlaps, clipping, or padding issues.\\
4. Consistency with design principles and patterns: Layout and components follow standard design guidelines and feel cohesive.\\[6pt]
Please provide the overall ratings of this image: \texttt{[REWARD]}
\end{promptbox}
\caption{The fixed judge prompt used to query JADE during training and inference. The \texttt{[REWARD]} token marks the position from which the pre-final layer representation is extracted for the reward projection head.}
\label{fig:judge_prompt}
\end{figure}

\paragraph{Hardware.} All experiments are run on NVIDIA A100 80GB GPUs. JADE (Section~\ref{sec:jade_training}) is trained on 8 GPUs. Canvas and all-element noise-injection configurations (Section~\ref{sec:noising}) are run across 2 GPUs: one GPU hosts both the judge and a copy of the layout generator, while the second GPU hosts only the layout generator. This split supports the epoch-pipelining scheme described next (Section~\ref{sec:compute_supp}): the generator copy on the second GPU produces the next epoch's rollouts while the first GPU's generator/judge pair renders, judges, and backpropagates the current epoch's noise update. Weights fine-tuning configurations instead use 3 GPUs, since backpropagating through the full generator backbone leads substantially larger memory requirements (Table~\ref{tab:flops}).
 
\subsubsection{Compute Cost and Runtime Optimizations}
\label{sec:compute_supp}

Table~\ref{tab:flops} reports the forward, backward, and total compute cost of a single TesTAR refinement step (TFLOPs, mean over 5 samples at $\texttt{reinforce\_k}=20$), broken down by noise-injection configuration (Section~\ref{sec:noise_inject}). The forward pass is dominated by the repeated generator rollouts and JADE scoring calls (Section~\ref{sec:hyperparams}) and is therefore effectively constant across configurations; the backward-pass cost, in contrast, scales with how much of the pipeline $\xi_\phi$'s gradient must pass through, from a single noised canvas or element (\texttt{canvas\_pixel}, \texttt{elements\_pixel}) up to the full generator backbone (\texttt{weights\_all}).
 
\begin{table}[t]
\centering
\begin{tabular}{lccc}
\toprule
Noising Medium & Forward & Backward & Total $\downarrow$ \\
\midrule
{Canvas } & 428.3 & 69.8 & 498.2 \\
{All elements} & 428.3 & 72.1 & 500.5 \\
{VIT (L12)} & 428.3 & 69.5 & 497.8\\
{VIT(L18)} & 428.3 & 69.6 &  498.0\\
{LM(L18)} & 428.3 & 69.2 & 497.5\\
{Connector $\theta$} & 428.3 & 881.4 & 1309.7 \\
{ViT $\theta$} & 428.3 & 905.8 & 1334.2 \\
{LLM $\theta$} & 428.3 & 1282.0 & 1710.3 \\
{All $\theta$} & 428.3 & 1307.4 & 1735.8 \\
\bottomrule
\end{tabular}
\caption{Forward, backward, and total compute cost (\textbf{TFLOPs}, mean over 5 varied-length samples at $\texttt{reinforce\_k}=20$) of a single TesTAR refinement step under each noise-injection configuration. $\theta$ refers to the weights of that particular component}
\label{tab:flops}
\end{table}
 
We additionally optimized the wall-clock cost of refinement itself, bringing it down from $\sim$50 minutes per sample to $\sim$5 minutes per sample; all other timings reported in this paper are \emph{after} these optimizations (i.e., the $\sim$5-minute figure). The reduction comes from three changes:
 
\begin{itemize}
    \item \textbf{KV-cache reuse across rollouts.} Rather than re-running the prompt together with each of the $k$ rollout continuations through the generator's language-model backbone, the prompt's KV cache is computed \emph{once} and reused for all $k$ forward passes, each of which then only processes its own short generated suffix ($\sim$100 tokens).
    \item \textbf{Pipelining render/judging against backpropagation.} Rendering and judging a batch of rollouts takes $\sim$5s/epoch, and the backward pass to update $\xi_\phi$ takes another $\sim$5s/epoch. Rather than running these sequentially, we overlap them: while the current epoch's weights are being updated, the (stale, not-yet-updated) noised canvas from the previous epoch is already sent forward for generation and judging. This introduces a one-epoch off-policy lag between the noise used for rollouts and the noise used for the gradient step, which we find empirically does not affect final refinement quality (synchronous updates reach the same 38.5\% GPT-5.4 win rate on Crello/i-Design).
\end{itemize}


\subsubsection{Generalization Claim}
\label{sec:generalization_supp}
\begin{figure*}[t]
    \centering
    \includegraphics[width=0.6\textwidth]{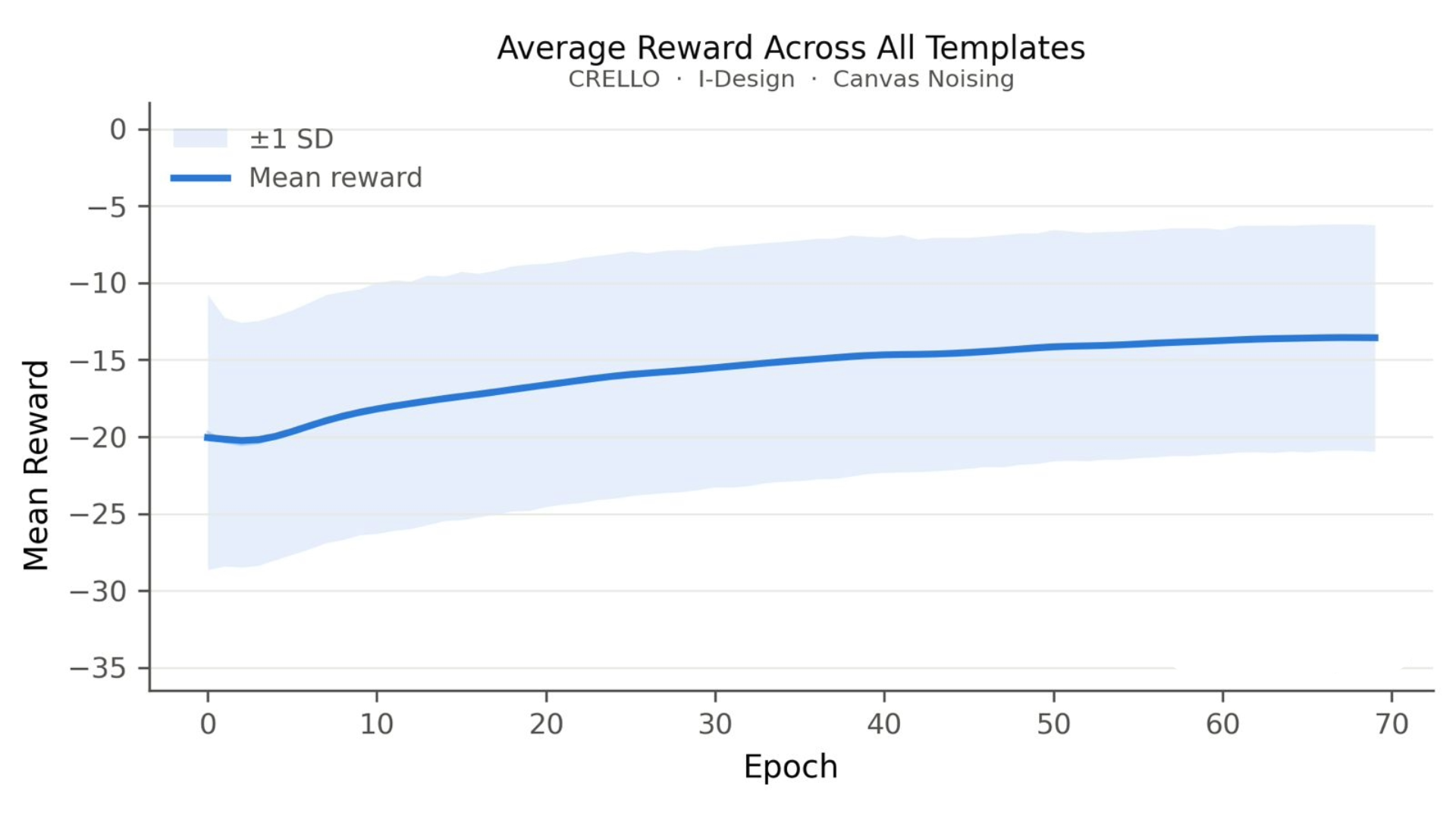}
    \caption{\small \textbf{Crello average reward curve.} The graph shows at each epoch, the reward, averaged across all templates. The light blue region marks one standard deviation.}
    \label{fig:graphCrello}
\end{figure*}

\begin{figure*}[t]
    \centering
    \includegraphics[width=0.6\textwidth]{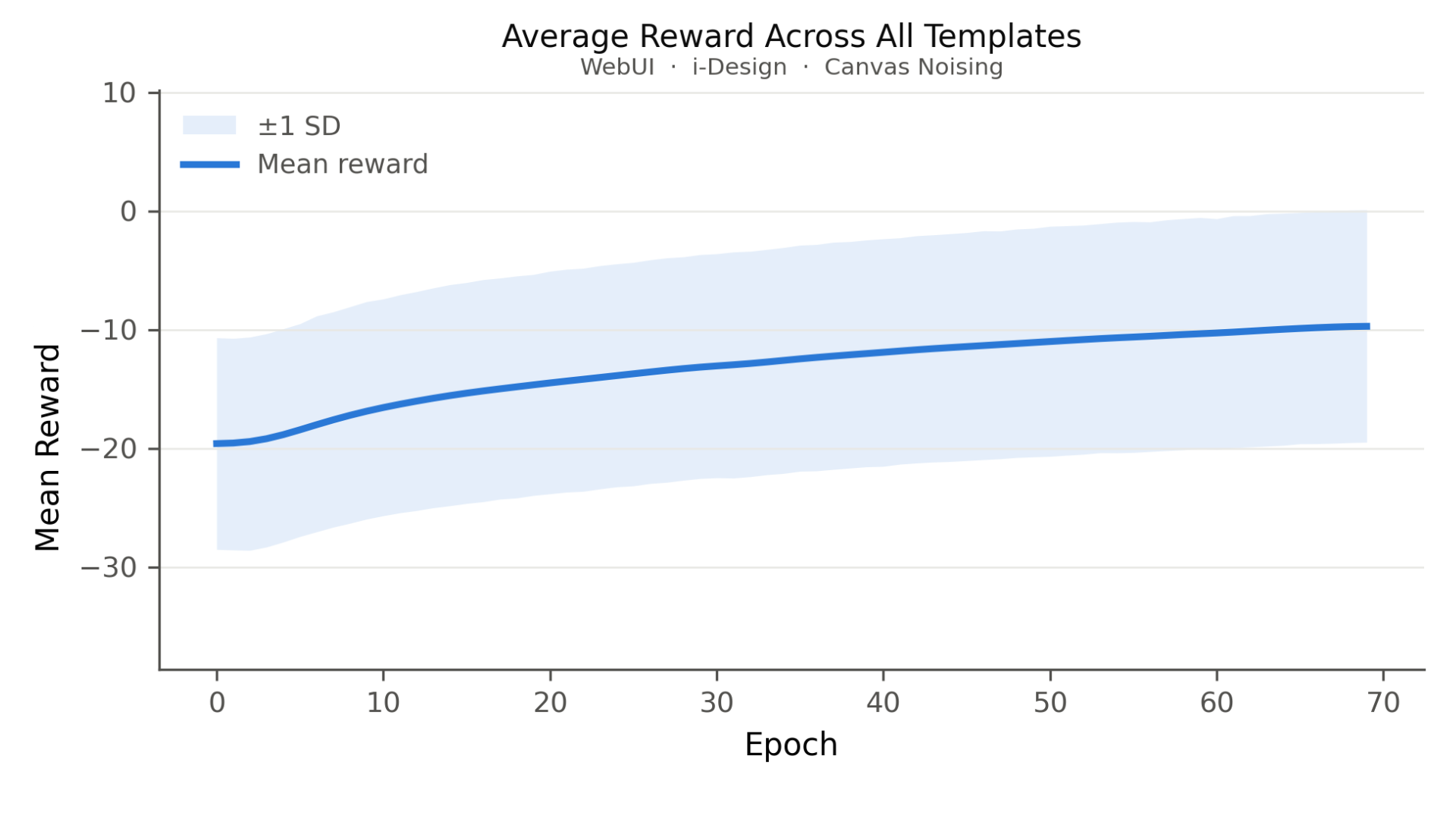}
    \caption{\small \textbf{WebUI average reward curve.} The graph shows at each epoch, the reward, averaged across all templates. The light blue region marks one standard deviation. }
    \label{fig:graphWebUI}
\end{figure*}

Consistent gains from each unrefined row to its -R counterpart across all backbones and datasets establish TesTAR as a powerful, generalizable refinement paradigm for any generator featuring a ViT-style visual encoder with identifiable canvas tokens (Section~\ref{sec:noise_inject}).
In addition, figures~\ref{fig:graphCrello} and~\ref{fig:graphWebUI} plot the average test reward over all templates across epochs, clearly showing sustained gains across datasets.

\subsection{Human Study Protocol}
\label{sec:human_study_supp}
This section expands on the setup and annotator pool described in Section~\ref{sec:human_agreement}.
 
\paragraph{Annotator recruitment.} We recruit annotators across three levels of design expertise, professional digital designers, design students, and non-design-background students, aged 21--45, so that agreement rates reflect broad aesthetic preference rather than one narrow rater profile. Before filtering, Crello and CGL are each rated by 12 annotators (5 with a design background); WebUI, a smaller and more specialized domain, is rated by 8 annotators (3 with a design background). We report every ranking-based and agreement metric both in aggregate and stratified by rater expertise, to test whether JADE's human alignment holds uniformly or is concentrated in one subgroup.
 
\paragraph{Representative sampling.} For each of Crello, CGL, and WebUI, we extract DINOv2 features for every rendered template in the dataset, cluster them with $K$-means (the number of clusters $K$ chosen by silhouette score), and draw the 100-template evaluation subset proportionally to cluster size. This preserves the parent dataset's element-count distribution and element-type composition in the 100-sample subset used for annotation, rather than sampling templates uniformly at random and risking a subset skewed toward whichever layout style happens to dominate the full dataset.
 
 
\paragraph{Post-hoc filtering.} After collection, we apply two filters to each dataset's annotator panel. A speed filter drops any annotator averaging under 6 seconds per template, on the grounds that this is too fast to reflect genuine deliberation over the three layouts. An agreement filter drops annotators falling below a Fleiss' $\kappa$ of $0.04$ (the panel's confidence in its own consensus) or a Kendall's $\tau$ of $0.45$ against the panel consensus ranking (the annotator's individual agreement with the crowd). Applying both filters leaves the Crello panel unchanged at 12 annotators, reduces the CGL panel from 12 to 10, and reduces the WebUI panel from 8 to 6.
 
\paragraph{Pairwise scoring for general-purpose judges.} JADE and HPSv3 are trained specifically to assign an absolute aesthetic score to a single rendered layout, so both score each of the three layouts in a triplet independently, exactly as at training/inference time. Every other judge in Table~\ref{tab:score_diff_corr}, GPT-5.4, Claude Sonnet 4.6, GPT o3, Qwen3.5-9B, Qwen3.5-27B, Gemma-4-31B, and Qwen3-VL-Thinking judges, has no absolute-scoring behavior we trust, so we query it with pairwise comparisons instead: for a triplet $(L_\text{init}, L_\text{refined}, L_\text{gt})$ we form the three unordered pairs and show each of them to the judge in both orders, $(L_\text{init}, L_\text{gt})$, $(L_\text{gt}, L_\text{init})$, $(L_\text{gt}, L_\text{refined})$, $(L_\text{refined}, L_\text{gt})$, $(L_\text{init}, L_\text{refined})$, $(L_\text{refined}, L_\text{init})$, for six calls per triplet, the second pass of each pair controlling for any position bias in how the two layouts are presented. Each call returns a single winner, or a tie. We convert the six win/loss/tie outcomes into a per-layout score with the same Borda-count logic used to aggregate human rankings: a layout earns one point for every pairwise call it wins (half a point for a tie), out of the four calls it participates in, giving each layout a score in $\{0, 0.5, 1, \ldots, 4\}$. This lets every judge in Table~\ref{tab:score_diff_corr}, independent-scoring or pairwise, end up with one scalar score per layout that is compared against the human Borda consensus in exactly the same way.
 
\paragraph{Score-magnitude correlation, per pair.} Table~\ref{tab:score_diff_corr} in the main text pools all three pairwise comparisons,$(L_\text{gt}, L_\text{init})$, $(L_\text{gt}, L_\text{refined})$, and $(L_\text{init}, L_\text{refined})$,into a single correlation per judge per dataset. Concretely, for a pair $(A, B)$ we take $x = \text{score}_\text{judge}(A) - \text{score}_\text{judge}(B)$ from the judge's own raw per-template scores, and $y = \text{borda}(A) - \text{borda}(B)$ from the filtered human-annotator consensus, over every sample where both layouts in the pair have a recorded score; $y > 0$ indicates the crowd preferred $A$ over $B$, and its magnitude reflects how lopsided that preference was across the panel. Pearson $r$, Spearman $\rho$, and Kendall $\tau_b$ are computed on each of the three pairs individually as well as on the pooled set combining all samples from all three pairs; Table~\ref{tab:score_diff_corr} reports only the pooled figures for space.
 
\paragraph{On JADE's WebUI gap.} Table~\ref{tab:score_diff_corr} shows JADE's score-magnitude correlation dropping slightly from Crello/CGL to WebUI, while several general-purpose judges (Qwen3.5-27B, Claude Sonnet 4.6, GPT o3, GPT-5.4) instead improve on WebUI relative to Crello/CGL. We do not observe this as a conventional degrade-on-transfer generalization gap, since it is asymmetric: JADE's own drop is modest, but the other judges' gains are large. One plausible reading is that WebUI's UI-centric layouts are more compositionally regular than Crello/CGL's posters, so a clear win/loss in element placement or alignment produces a starker, easier-to-calibrate score gap for any judge, general-purpose or specialized. JADE's advantage on Crello and CGL, by contrast, is built specifically from Bradley-Terry training on geometric and compositional perturbations of poster-style layouts (Section~\ref{sec:perturbation}), which may confer sensitivity to subtler aesthetic cues, fine alignment, spacing, visual hierarchy, that matter more in that domain than in WebUI's simpler component-based layouts. We leave a full investigation of this asymmetry to future work.
 
\subsection{Gradient-Free Baselines with fixed Rollout Budget}
\label{sec:rollout_budget_supp}
To verify that TesTAR's gains stem from policy-gradient optimization of $\xi_\phi$ rather than increased test-time sampling alone, we evaluate three \textbf{gradient-free baselines} on a 100-template Crello subset using i-Design under an identical budget of $1{,}400$ rollouts per template (constant sampling temperature $T = 0.7$, selecting the candidate with the highest JADE score): (i) \textbf{Best-of-$N$ (Clean)}, sampling directly from the unperturbed canvas; (ii) \textbf{Gaussian Noise (Unoptimized)}, sampling with fixed 5-blob Gaussian initialization ($\sigma = 0.08$); and (iii) \textbf{Uniform Noise (Unoptimized)}, sampling with fixed full-canvas uniform noise.

As shown in Table~\ref{tab:rollout_baselines}, TesTAR's 70-step refinement outperforms all gradient-free baselines on GPT-5.4 win rate ($38.5\%$) as well as JADE win rate ($17.0\%$). In a direct head-to-head GPT-5.4 comparison against Best-of-$N$, TesTAR achieves a $52\%$ win rate ($17$ wins, $13$ losses, $70$ ties). Table~\ref{tab:epoch_progression} further tracks intermediate snapshots at epochs $0, 20, 40, 60,$ and $70$, confirming steady improvements from the unoptimized Epoch-0 canvas ($22.5\%$ GPT-5.4 win rate, $2.0\%$ JADE win rate) to the final refined output ($38.5\%$ and $17.0\%$).

\begin{table}[t]
\small
\setlength{\tabcolsep}{1mm}
\centering
\begin{tabular}{lcccc}
\toprule
Method & GPT-5.4(\%) & JADE(\%)  \\
\midrule
Refine (Ep.\ 0)  & 22.5 & 2.0  \\
Gaussian Noise   & 28.0 & 14.0 \\
Uniform Noise    & 37.0 & 13.5  \\
Best-of-$N$      & 35.5 & 14.0 \\
\textbf{TesTAR (70 ep.)} & \textbf{38.5} & \textbf{17.0} \\
\bottomrule
\end{tabular}
\caption{Comparison of gradient-free sampling baselines ($1{,}400$ rollouts, $T = 0.7$, JADE selection) against 70-step TesTAR refinement on 100 Crello templates (i-Design). Ties against ground truth count as $0.5$, as the above convention.}
\label{tab:rollout_baselines}
\end{table}

\begin{table}[t]
\small
\setlength{\tabcolsep}{1mm}
\centering
\begin{tabular}{cccc}
\toprule
Epoch & GPT-5.4(\%) & JADE(\%) & mIoU (E/T) \\
\midrule
0  & 22.5 & 2.0  & 0.342 / 0.375 \\
20 & 33.5 & 8.0  & 0.366 / 0.418 \\
40 & 35.5 & 13.0 & 0.371 / 0.423 \\
60 & 36.0 & \textbf{17.5} & 0.379 / 0.424 \\
70 & \textbf{38.5} & 17.0 & \textbf{0.384} / \textbf{0.430} \\
\bottomrule
\end{tabular}
\caption{Refinement progression across optimization epochs on 100 Crello templates (i-Design). Epoch 0 denotes the initial noised canvas prior to gradient updates. E/T denotes element-mean / template-mean mIoU.}
\label{tab:epoch_progression}
\end{table}

\subsection{LaDeCo: An Additional Ablation for Iterative Generators}
\label{sec:ladeco_supp}

Unlike the single-pass autoregressive generators evaluated in Section~\ref{sec:refinement} (AesthetiQ, I-Design, PosterLLaMA, PosterLLaVA), LaDeCo~\cite{lin2024elementsdesignlayeredapproach} generates a layout through $N=4$ sequential stages: each stage predicts a set of layout position tokens, which are passed through the same non-differentiable renderer $\mathcal{R}$ used elsewhere in our framework to produce an image, and this rendered image becomes the input to the next stage. Because $\mathcal{R}$ is non-differentiable and sits between every pair of consecutive stages, TesTAR cannot perturb a single shared canvas input and backpropagate through the full $N$-stage pipeline; instead, we refine LaDeCo stage-by-stage.

\paragraph{Stage-wise refinement procedure.}
We refine each of the $N=4$ stages in sequence, from stage 1 to stage $N$, allocating $N_\text{epochs}/4$ optimization steps to each stage. To refine stage $i$, we inject a learnable noise $\xi_\phi^{(i)}$ into stage $i$'s input and sample 20 rollouts, yielding 20 candidate sets of stage-$i$ position tokens. Each of these 20 outputs is forwarded \emph{greedily} (deterministically, without further sampling) through the remaining stages $i+1, \ldots, N$, producing 20 final rendered images. These images are scored by JADE, giving 20 rewards. A REINFORCE loss is formed from stage $i$'s sampled position tokens and their corresponding rewards, and backpropagated once to update only $\xi_\phi^{(i)}$; the generator itself remains frozen throughout, consistent with Section~\ref{sec:rl}. Once stage $i$'s noise has been optimized, its refined rendered output is fixed and used as the input for refining stage $i+1$, and the procedure repeats. Stage $N$ is refined the same way, except its 20 rollouts are scored directly, with no further stages to forward through.
 
LaDeCo has 4 stages: stage 1 is refined by injecting noise into stage 1's input, sampling 20 rollouts, forwarding each of the 20 resulting position-token sets greedily through stages 2, 3, and 4, rendering and scoring the 20 images with JADE, and backpropagating the REINFORCE loss to update only the stage-1 noise. Stage 2 is then refined analogously: noise is injected into stage 2's input, i.e., the now-fixed, refined rendered output of stage 1; 20 rollouts of stage 2 are sampled, each forwarded greedily through stages 3 and 4, rendered and scored by JADE, and the loss updates only the stage-2 noise. Stages 3 and 4 follow the same pattern in turn, each time injecting noise into that stage's input (the previous stage's now-fixed refined output) and using the remaining downstream stages to render and score the 20 rollouts.
 
This staged procedure tests whether TesTAR's canvas-only noise-injection refinement generalizes from single-pass generation to iterative, multi-stage generation paradigms.


\section{Media Supplement}
\label{sec:media_supplement}

 

The attached Media Supplement folder contains qualitative samples from each dataset. Thes help visualize the learned canvas noise $\xi$ alongside the corresponding initial and refined layouts for some representative samples. The noise patterns are spatially structured: rather than distributing uniformly across the canvas, high-magnitude perturbations concentrate near element boundaries and regions where the initial generation exhibits overlap or misalignment. This structure emerges entirely from the REINFORCE signal without any explicit spatial supervision, suggesting that the ViT's patch-token representation allows localized noise to steer layout decisions for specific elements. The refined outputs confirm that these perturbations are functionally meaningful, element alignment and spacing improve visibly in each case, rather than being arbitrary pixel-level artifacts.
 

\end{document}